\documentclass[10pt]{article} 

\PassOptionsToPackage{table}{xcolor}

\usepackage{amsmath}
\usepackage{amssymb}
\usepackage{mathtools}
\usepackage{amsthm}
\usepackage{multirow}
\usepackage[accepted]{tmlr}

\theoremstyle{plain}

\newtheorem{proposition}{Proposition}
\newtheorem{lemma}{Lemma}

\theoremstyle{definition}

\theoremstyle{remark}

\usepackage{hyperref}
\usepackage{url}
\usepackage{algorithm}

\usepackage{algorithmic}
\usepackage{booktabs}
\usepackage{graphicx}
\graphicspath{{../}{./}} 
\usepackage[table]{xcolor}
\usepackage{bm}
\usepackage{pifont}
\usepackage{enumitem}

\newcommand{\mymethod}{UnicornNet}

\newcommand{\cmark}{\ding{51}}  
\newcommand{\xmark}{\ding{55}}  

\title{Unimodal, Calibrated, and Order-Aware: A Deep Architecture for Reliable Ordinal Regression}

\author{\name Guy Ben Razon \email guybenr@outlook.com \\[4pt]
        \name Daniel Bazar \email daniel.bazar@biu.ac.il \\[4pt]
        \name Jonathan Svirsky \email jonathan.svirsky@biu.ac.il \\[4pt]
        \name Uri Shaham \email uri.shaham@biu.ac.il \\[4pt]
        \addr Department of Computer Science, Bar-Ilan University}

\def\month{12}
\def\year{2026}
\def\openreview{{\upshape\url{https://openreview.net/forum?id=jtCnSIJ3r5}}}

\begin{document}
\maketitle

\begin{abstract}
  Ordinal regression is a supervised machine learning technique aimed at predicting the value of a discrete dependent variable with an ordered set of possible outcomes. It is often hindered by a trade-off between respecting the inherent order of classes and producing calibrated probability estimates. While methods based on maximum likelihood generally perform well in terms of calibration, they disregard the ordinal nature of the labels. Conversely, Optimal Transport explicitly models this order but generates poorly calibrated outputs. To resolve this conflict, we propose \mymethod, the first approach to address all three critical properties while guaranteeing unimodality: it leverages an \textbf{optimal transport (OT) loss} to model the ordinal structure, employs a novel accuracy-preserving procedure that encourages \textbf{well-calibrated probabilities}, and incorporates an architectural design that enforces \textbf{unimodality} of the output distribution, a key inductive bias for many real-world ordinal regression tasks. On six real-world image benchmarks and a tabular dataset, \mymethod\ matches or improves upon recent deep ordinal regression models on both accuracy and calibration metrics, while enforcing unimodality. Our code is available at \url{https://github.com/shaham-lab/UnicornNet}.
\end{abstract}

\section{Introduction}\label{sec:intro}

Ordinal regression is an area of supervised machine learning where the goal is to predict the value of a discrete dependent variable whose set of (symbolic) possible values is ordered. Despite often being overshadowed by more common tasks like classification and regression, ordinal regression covers a wide range of important applications, such as medical severity grading, credit rating, age estimation, and many more~\citep{de2020deep, wienholt2024ordinal, niu2016ordinal, kim2012corporate}.

Ordinal regression assumes a label space $\mathcal{Y} = \{1, 2, \ldots, k\}$ endowed with a total order relation $\preceq$, such that $1 \preceq \ldots \preceq k$. Unlike standard classification, ordinal regression must account for this inherent order among classes. A natural approach when dealing with ordinal evaluation metrics like Mean Absolute Error (MAE) is to employ cost-sensitive loss functions where the penalty for misclassification increases strictly with the ordinal distance between predicted and true labels. For instance, predicting class ``1'' when the true class is ``4'' incurs a higher penalty than predicting ``3'', reflecting the severity of the prediction error.

In many real-world ordinal regression tasks, a desirable property is that the predicted probability distributions will be unimodal. A $k$-level multinomial distribution is unimodal if there exists $j \in \{1,\ldots,k\}$ such that $\mathbb{P}(Y=1) \le \ldots \le \mathbb{P}(Y=j) \ge \ldots \ge \mathbb{P}(Y=k)$, where $Y$ is a random variable. In such tasks, unimodality is a natural requirement -- for example, when predicting tumor grades, a bimodal prediction suggesting either grade ``1'' or ``4'' but not ``2'' or ``3'' would be counterintuitive and unreliable. While several recent works have identified this issue in deep ordinal regression~\citep{gao2017deep, diaz2019soft, liu2019unimodal, liu2020unimodal}, existing approaches often only encourage unimodality through soft targets rather than enforcing it, which proves suboptimal. However, unimodality is an inductive bias that does not suit every task. It is appropriate when the label reflects a single ordered quantity, such as age or disease severity, but less so when the label distribution is multi-modal, for example when raters strongly disagree or the data mix groups with different labeling patterns. \mymethod\ is designed for the former case.

Notably, the choice of training objective significantly impacts both the model's ability to capture ordered relationships and its calibration quality. Many ordinal regression methods, including the Proportional Odds Model (POM) and recent deep learning approaches~\citep{belharbi2019non, vargas2020cumulative, fu2018deep}, employ maximum likelihood training. While some of these encode order through their parameterization, the likelihood objective itself depends only on the probability assigned to the true class and is insensitive to how the remaining mass is distributed over the ordered incorrect classes, making it non-cost-sensitive for order-aware metrics such as MAE. While maximum likelihood often yields well-calibrated probabilities (where, for example, a 90\% predicted probability corresponds to events occurring 90\% of the time), alternative losses like Optimal Transport (OT) ~\citep{hou2016squared, beckham2017unimodal, liu2019unimodal} better capture label order but tend to produce overly peaked distributions that compromise calibration, as we will describe next.

In this manuscript, we introduce \mymethod, a novel deep learning approach for ordinal regression that is the first to resolve the three fundamental challenges of the task. Specifically, (i) it enforces unimodality of the output distribution through architectural design, (ii) it effectively captures the ordered relationships among classes using OT as a training objective, and (iii) it introduces a post-training calibration step that produces better-calibrated probability estimates while preserving accuracy, thereby mitigating the calibration limitations of OT. Our analysis further reveals that OT objectives inherently favor sharply peaked distributions, providing a principled explanation for the observed calibration issues in OT-trained models. To the best of our knowledge, \mymethod\ is the first framework to guarantee unimodality while jointly addressing ordering consistency and calibration. Experimental results, summarized in Table \ref{tab:avg_6datasets}, on six real-world image benchmark datasets demonstrate that \mymethod\ performs on par with or better than several state-of-the-art approaches in both prediction accuracy and probability calibration.

\section{Related Work}\label{sec:related}

Ordinal regression has a long history in machine learning and statistics, with recent work focusing on deep learning-based methods. A common approach reformulates the task as multi-label classification~\citep{fu2018deep,liu2017deep,liu2018constrained,vishnu2019data,berg2020deep,cheng2008neural,li2021learning}, where the task is framed as predicting a sequence of binary decisions indicating whether the target label exceeds each possible threshold. However, this approach has two key issues: (1) the predicted cumulative probabilities are not always consistent (i.e., non-increasing), and (2) even when consistency is enforced~\citep{liu2018ordinal, shi2023deep, cao2020rank}, the resulting class probabilities are often not unimodal~\citep{liu2019probabilistic,vargas2020cumulative,pan2018mean,kook2020deep}. At the other extreme, ordinal labels can be treated as continuous-valued targets, as in continuous representation learning~\citep{zha2023rank} and imbalanced regression~\citep{yang2021delving}, which operate over a real-valued continuum rather than a finite set of ordered categories. Ordinal regression sits between these two views: it predicts discrete labels, as in classification, while accounting for their order, as in regression.

One elegant way to ensure unimodal output probabilities is to model the conditional distribution using a Poisson or Binomial distribution~\citep{beckham2017unimodal}, both inherently unimodal. The model predicts a scalar parameter ($\lambda$ for Poisson, $p$ for Binomial), which is mapped to a normalized probability mass function. A shared parameter $\tau$ controls the shape of the distribution. While architecturally convenient, this approach cannot flexibly express uncertainty, as a single parameter governs both the mode and the scale. 

Another approach promotes unimodality by training with soft targets, smoothed label distributions that assign nonzero probabilities to nearby classes to reflect ordinal structure~\citep{gao2017deep,diaz2019soft,liu2019unimodal,liu2020unimodal}. However, this has two key drawbacks. First, unimodality is encouraged but not guaranteed; as shown in our experiments, such models can still produce non-unimodal outputs. Second, soft targets use a fixed decay pattern that encodes no uncertainty, making them equivalent to one-hot labels in terms of information content. Other methods include using additional loss terms~\citep{li2022unimodal,cardoso2023unimodal} or constrained optimization~\citep{belharbi2019non}, but these offer no guarantees at test time.

Several works train with cross-entropy and one-hot or binary targets~\citep{belharbi2019non,vargas2020cumulative,fu2018deep,beckham2017unimodal,berg2020deep,vishnu2019data,cardoso2023unimodal,yamasaki2022unimodal}, and accuracy-preserving calibration has been proposed to improve these models~\citep{esaki2024accuracy}. However, with one-hot targets, cross-entropy reduces to the negative log-probability of the true class, making it insensitive to the remaining mass. This ignores class order and limits effectiveness in ordinal settings where metrics like MAE matter. While cross-entropy encourages calibrated probabilities~\citep{lakshminarayanan2017simple}, it is not cost-sensitive. To incorporate order, some works use OT loss~\citep{hou2016squared,beckham2017unimodal,liu2019unimodal}, which captures ordinal structure as a cost-sensitive loss. However, as will be discussed, OT loss tends to produce overconfident predictions.

\begin{table}[t]
\centering
\caption{Summary Table Reporting the Average Performance Across Six Image Datasets.
The Full Per-Dataset Results Are Provided in Table~\ref{tab:real_results}.
Lower MAE/ECE is Better; Higher Unimodality is Better.}
\label{tab:avg_6datasets}
\resizebox{0.5\linewidth}{!}{
\begin{tabular}{lccc}
\toprule
Method &  MAE $\downarrow$ & Unimodality (\%) $\uparrow$ & ECE $\downarrow$ \\
\midrule
Beckham and Pal & 0.597 & 100.0 & 0.170 \\
Liu et al.      & 0.515 & 46.7  & 0.227 \\
DLDL            & 0.582 & 75.2  & 0.317 \\
SORD            & 0.532 & 97.5  & 0.102 \\
POM             & 0.548 & 55.0  & 0.293 \\
UnimodalNet     & 0.553 & 100.0 & 0.305 \\
CORN            & 0.565 & --    & --    \\
ORCU            & 0.508 & 100.0 & 0.095 \\
\rowcolor{green!15}
\mymethod\      & \textbf{0.483} & \textbf{100.0} & \textbf{0.073} \\
\bottomrule
\end{tabular}
}
\end{table}

Closely related to our work, ORCU~\citep{kim2025calibrationordinalregressionnetworks} jointly promotes unimodality and calibration through a soft ordinal encoding and a regularization term. However, its soft encoding is fixed and data-independent, and unimodality is encouraged rather than guaranteed; in contrast, \mymethod\ learns the distribution 
location and scale
from data and guarantees unimodality by construction.

In summary, to the best of our knowledge, no existing work has successfully met all three fundamental requirements for an effective ordinal regression model:
    (i) Ensuring unimodality in the output distribution, ideally through architectural design;
    (ii) Aligning the training objective function with the ordinal nature of the label space;
    (iii) Reflecting the model's uncertainty in the decay of the output probabilities, preferably with well-calibrated probabilities.
These requirements led to the development of \mymethod.

\section{Preliminaries}\label{sec:preliminaries}  

\subsection{The Proportional Odds Model}\label{sec:pom}
\begin{figure}[t]
    \centering
    \begin{minipage}{0.48\textwidth}
        \centering
        \includegraphics[width=\linewidth]{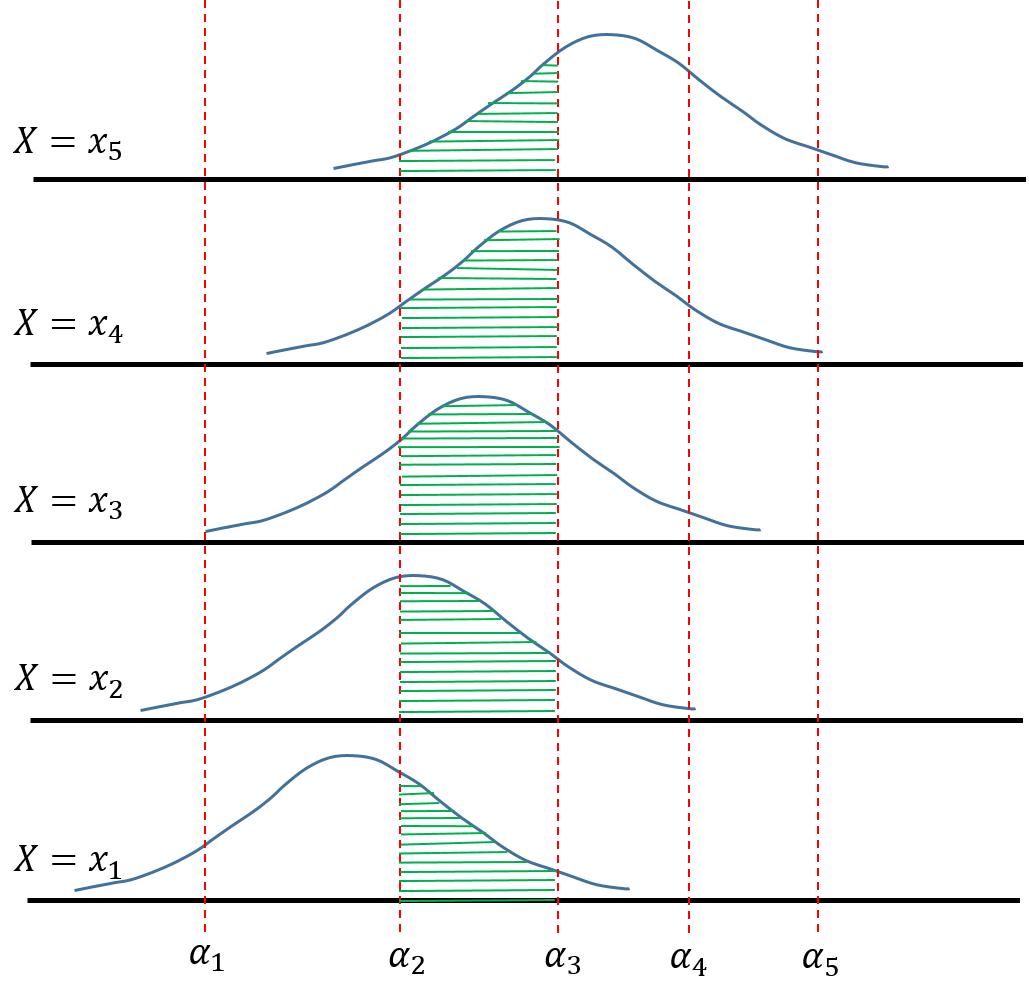}
        \caption{The Proportional Odds Model. $\bm {x_i}$ is a realization of $\bm X$. The standard logistic density is shifted by $\bm \beta^T \bm{x_i}$. The thresholds $\bm \alpha_j$ define the bins which determine the probability predicted by the model to each class. For example, the green area defines the probability $\mathbb{P}(Y=3|\bm X=\bm x;\bm \alpha, \bm \beta)$.}
        \label{fig:pom}
    \end{minipage}\hfill
    \begin{minipage}{0.48\textwidth}
        \centering
        \includegraphics[width=0.8\linewidth]{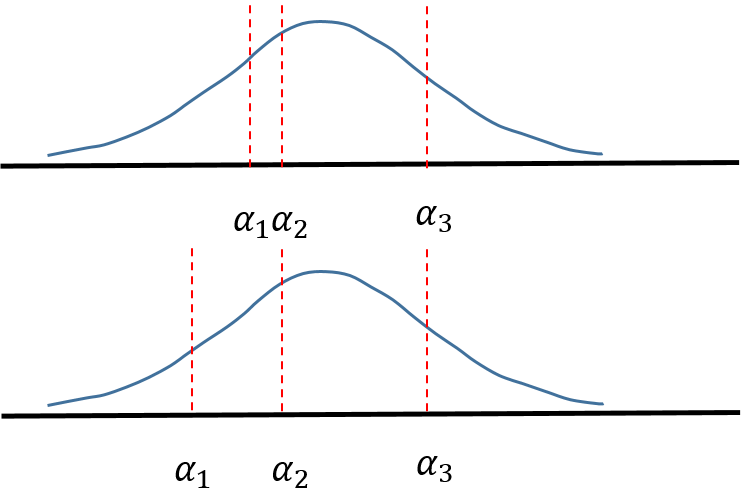}
        \caption{Limitations of POM. The plots show two examples illustrating key limitations of POM: (1) it can produce non-unimodal probability outputs—for instance, $\mathbb{P}(Y{=}2|\bm X=\bm x)$ can be lower than both $\mathbb{P}(Y{=}1|\bm X=\bm x)$ and $\mathbb{P}(Y{=}3|\bm X=\bm x)$; (2) its likelihood is insensitive to how incorrect probabilities are distributed—as long as the correct class (e.g., 3) gets the same mass, the likelihood remains unchanged, even if more mass is assigned to nearby classes in one case.}
        \label{fig:likelihood}
    \end{minipage}
\end{figure}

Let $(\bm X,Y)\in\mathcal{X}\times\mathcal{Y}$ be random variables, having joint probability $\mathcal{P}_{XY}$, where $\mathcal{X}=\mathbb{R}^d$,  $\mathcal{Y} = \{1,\ldots,k\}$, and $1,\ldots,k$ are considered as symbols. Let $\preceq$ be an order relation defined on $\mathcal{Y}$ such that $1 \preceq\ldots\preceq k$.
The proportional odds model is parametrized by $\bm\alpha \in \mathbb{R}^{|\mathcal{Y}|-1}, \bm\beta \in \mathbb{R}^d$ and applies to data $\{(\bm{x_i}, y_i)\}_{i=1}^n$, sampled  i.i.d.\,from $\mathcal{P}_{XY}$. Let $\bm\epsilon$ be a logistic random variable (thus having a sigmoid cumulative distribution function $F(x)=\frac{1}{1 + \mathrm{e}^{-x}}$). 
The entries of $\bm\alpha$ are used to define the cumulative conditional probabilities via
\begin{align}
    &\mathbb{P}(Y \preceq j | \bm X =\bm x; \bm\alpha, \bm\beta) = \notag \\
    &=\mathbb{P}(\bm\beta^T \bm x + \bm\epsilon\le \bm \alpha_j | \bm X=\bm x; \bm\alpha, \bm\beta) = \nonumber \\
    &= F(\bm \alpha_j - \bm\beta^T \bm x) 
    \label{eq:pom}
\end{align}
As in logistic regression, this yields linear log-odds (logits), however, defined over 
cumulative terms
\begin{equation}
    \gamma_j 	\equiv \log\frac{\mathbb{P}(Y \preceq j | \bm X=\bm x)}{\mathbb{P}(Y \succ j | \bm X=\bm x)} = \bm \alpha_j - \bm\beta^T \bm x\notag
\end{equation}
It is convenient to interpret Eq.~\eqref{eq:pom} by viewing $\bm \beta^T\bm x$ as a factor that shifts the standard logistic density function, while the $\alpha_j$ terms are thresholds, with respect to which the cumulative probabilities are defined. This is depicted in Fig.~\ref{fig:pom}.

Let $(\bm x, y)$ be a realization of $(\bm X,Y)$. The likelihood assigned by the model to $(\bm x,y)$ is
\begin{align}
    &\mathbb{P}(Y=y | \bm X=\bm x; \bm \alpha, \bm \beta) = \notag \\
    &={\textit F}(\alpha_y - \bm \beta^T\bm x) - {\textit F}(\bm \alpha_{y-1} - \bm \beta^T\bm x), \label{eq:likelihood}
\end{align}
considering $\bm \alpha_0=-\infty$ and $\bm \alpha_k=\infty$.  
The model is typically trained in a standard fashion by maximizing the log-likelihood function on the training data.

Despite its popularity, POM has two main limitations. First, its output probabilities are not guaranteed to be unimodal (Fig.~\ref{fig:pom}). Second, the likelihood in Eq.~\eqref{eq:likelihood} depends only on the predicted probability of the true class, ignoring how the remaining mass is distributed. This neglects label order and may degrade performance (Fig.~\ref{fig:likelihood}). The same issue arises with ordinal likelihood~\citep{chu2005gaussian} and cross-entropy loss under one-hot targets. \mymethod\ will address these shortcomings. 

\subsection{Probability Calibration}\label{sec:calibration}

Probability Calibration refers to the alignment between the predicted probabilities generated by a classification model and the true, empirical probabilities observed in the data. For instance, it is anticipated that when a classification model assigns a probability of 0.8 to class $i$ for a certain sample, approximately $80\%$ of those samples would indeed belong to class $i$ based on their ground truth labels. Formally, the concept of calibration can be defined as \citep{wang2023calibration}:
\begin{equation}
\mathbb{P}(Y = i | {p_i(\bm X)}=q) = q,\quad \forall{q\in[0,1], i\in[k]}
\label{eq:calibration_def}
\end{equation}
Here, $k$ denotes the number of classes, $\bm X$ and $Y$ are random variables that represent the model input and the ground truth class, respectively, and ${p(\bm X)} \in \mathbb{R}^k$ where ${p_i(\bm X)}$ is a random variable that signifies the model's output probability for class $i$ given the random variable $\bm X$.

Denote $\bm {e_Y} \in \mathbb{R}^k$ as the one-hot encoding random vector of $Y$, so that the true conditional distribution of $Y$ given $\bm X = \bm x$ is $\mathbb{E}_{Y|\bm X}[\bm {e_Y} \mid \bm x]$, whose $i$-th entry is $\mathbb{P}(Y = i \mid \bm X = \bm x)$. A model whose outputs match this distribution, ${p}(\bm x) = \mathbb{E}_{Y|\bm X}[\bm {e_Y} \mid \bm x]$, satisfies Eq.~\eqref{eq:calibration_def} and is therefore calibrated. This motivates fitting the model outputs to the true conditional distribution. For each $\bm x$, the squared $L_2$ objective $\mathbb{E}_{Y|\bm X}\!\left[\|\bm {e_Y} - {p}(\bm x)\|_2^2 \mid \bm x\right]$ is minimized exactly when ${p}(\bm x) = \mathbb{E}_{Y|\bm X}[\bm {e_Y} \mid \bm x]$, since the conditional mean is the unique minimizer of the expected squared error. As this conditional distribution is unknown, we approximate the expectation using a single Monte Carlo sample, the observed one-hot label $\bm {e_y}$, i.e., minimize the following:

\begin{equation}
BS(\bm {e_y}, p(\bm x)) = {\|\bm {e_y} - {p}(\bm x)\|}_2^2 \label{eq:brier}
\end{equation}

This term is known as the Brier Score (BS) \citep{brier1950verification}.
BS is a well-known Proper Scoring Rule \citep{dawid2014theory}, which evaluates the accuracy of probabilistic predictions. Proper scoring rules are optimized when the probabilistic forecast matches the true probability distribution of outcomes. Therefore, we will use BS as a training objective to calibrate the model predictions.

\paragraph{Accuracy-Preserving Calibration} This type of calibration is performed by adjusting a model’s predicted probabilities to improve calibration without altering accuracy. Temperature Scaling \citep{guo2017calibration} learns a single temperature to rescale logits before softmax, while Adaptive Temperature Scaling \citep{balanya2024adaptive} generalizes this by learning an input-dependent mapping $T(\mathbf{x})$. As part of \mymethod, we introduce a calibration approach trained via BS that preserves accuracy. In contrast, more expressive post-hoc methods such as Dirichlet calibration~\citep{kull2019beyond} are not accuracy-preserving: they re-fit the full class distribution against one-hot targets and can therefore alter the predicted class, potentially degrading the MAE attained during OT training.

\subsection{Optimal Transport}\label{sec:opt_tran}

OT distance provides a principled way to measure the discrepancy between two probability distributions by quantifying the minimal effort required to transform one distribution into another under a given cost function.  
Specifically, let $\bm p$ and $\bm q$ be probability distributions over a finite metric space $M = \{1, \dots, k\}$, equipped with a cost function $c(i,j)$ between elements $i,j \in M$.  
When the target distribution $\bm q$ is a Dirac distribution concentrated on a single element $j \in M$, the OT distance reduces to
\begin{equation}
    \text{OT}(\bm p, \bm q) = \sum_{i} p_{i}\, c(i,j).
    \label{eq:ot}
\end{equation}
When $\bm p$ represents model outputs and $\bm q$ is a one-hot target, this objective is differentiable with respect to $\bm p$.  
The cost function $c$ can encode domain knowledge;
a natural choice is  $c(i,j) = |i-j|^m$ with $m \geq 1$.

Another theoretical motivation for incorporating OT in ordinal regression arises from Proposition 5.2 in \citet{frogner2015learning}. Let $\mathcal{H}$ be a hypothesis class of functions $h_\theta: \mathcal{\bm X} \to \Delta^k$, where $\Delta^k$ denotes the probability simplex over $k$ ordinal labels. Let $h_{\hat{\theta}}$ be the OT empirical risk minimizer. For an input $\bm x$, let $h_{\theta}(\bm x) \in \Delta^k$ be the predicted distribution, and $\bm {e_y}$ the one-hot vector corresponding to the true label $y \in \{1, \dots, k\}$. We define $\hat{y}_{\hat{\theta}}(\bm x):= \arg\max_j h_{\hat{\theta}}(\bm x)_j$ to be the predicted class. Then:

\begin{proposition} \citep{frogner2015learning}\label{prop:frogner}
For the cost function $c(i,j)=|i-j|$ and any $\delta > 0$, with probability at least $1-\delta$ it holds that
\[
\mathbb{E}_{\bm x,y} \left[ | \hat{y}_{\hat{\theta}} (\bm x) - y | \right] 
\leq \inf_{h_{\theta} \in \mathcal{H}} k \cdot \mathbb{E} \left[ \text{OT}(h_{\theta}(\bm x), \bm {e_y}) \right] + C
\]

\end{proposition}

Here, $C$ refers to a constant term that depends on $k, \delta$, the number of samples, the metric, and properties of the hypothesis space, such as its Rademacher complexity. The proposition implies that minimizing the OT loss leads to lower MAE by encouraging predictions that respect the ordinal structure of the labels, making it a well-suited loss function for ordinal regression tasks. A related, more general bound on ordinal misclassification error has been established via reductions to weighted binary classification~\citep{li2006ordinal}.

However, one drawback of OT as a loss function is its tendency to prioritize peaked distributions over the actual probabilities.
For instance, 
consider the conditional probabilities $\mathbb{P}(Y = 1 \mid \bm x) = 0.25$, $\mathbb{P}(Y = 2 \mid \bm x) = 0.5$, $\mathbb{P}(Y = 3 \mid \bm x) = 0.25$, and the cost function $c(i, j) = |i-j|$. Suppose two candidate model outputs: the calibrated $\bm{p} = [0.25, 0.5, 0.25]$, which equals the true conditional distribution $\bm{\pi}(\bm x)$ of $Y$ given $\bm X = \bm x$, and the peaked $\bm{e_2} = [0, 1, 0]$. For a one-hot label $\bm{e_y}$, Eq.~\eqref{eq:ot} gives $\text{OT}(\bm{p}, \bm{e_y}) = \sum_i p_i\,|i-y|$, so $\text{OT}(\bm{p}, \bm{e_1}) = 1$, $\text{OT}(\bm{p}, \bm{e_2}) = 0.5$, and $\text{OT}(\bm{p}, \bm{e_3}) = 1$, while $\text{OT}(\bm{e_2}, \bm{e_y}) = |2-y|$ equals $0$ at $y = 2$ and $1$ at $y \in \{1, 3\}$. Taking the expectation over $Y$ then gives $\mathbb{E}_{Y|\bm X}[\text{OT}(\bm{p}, \bm{e_Y}) \mid \bm x] = 0.25 \cdot 1 + 0.5 \cdot 0.5 + 0.25 \cdot 1 = 0.75$, whereas $\mathbb{E}_{Y|\bm X}[\text{OT}(\bm{e_2}, \bm{e_Y}) \mid \bm x] = 0.25 \cdot 1 + 0.5 \cdot 0 + 0.25 \cdot 1 = 0.5$. Although $\bm{p}$ is the calibrated output, the peaked $\bm{e_2}$ attains the lower expected OT loss, indicating that OT tends to favor peaked distributions over calibrated ones.

The following proposition formalizes this phenomenon for an arbitrary cost function and true conditional distribution; the proof is given in Appendix~\ref{app:prop_peaked}.
\begin{proposition}\label{prop:peaked}
Fix an input $\bm x$ with true conditional distribution $\bm{\pi}(\bm x)\in\Delta^k$, $\pi_i(\bm x)=\mathbb{P}(Y=i\mid \bm X=\bm x)$, and let
\[
R(\bm p) := \mathbb{E}_{Y|\bm X}\!\left[\text{OT}(\bm p, \bm{e_Y})\mid \bm x\right],\qquad \bm p\in\Delta^k,
\]
denote the expected OT loss of output $\bm p$ against one-hot label $\bm{e_Y}$. For any cost function $c$, $R$ is linear in $\bm p$ and therefore minimized at a vertex of the simplex: an optimal output is a one-hot vector $\bm{e_{i^\star}}$, where $i^\star$ is a class of least expected cost (a median of $\bm{\pi}(\bm x)$ when $c(i,j)=|i-j|$). Consequently, unless $\bm{\pi}(\bm x)$ is already concentrated on the classes of least expected cost, the calibrated output $\bm p=\bm{\pi}(\bm x)$ does not minimize the expected OT loss.
\end{proposition}
If several classes tie for the least expected cost, a calibrated output that is not one-hot can also minimize $R$. For $c(i,j)=|i-j|$, however, this happens only when $\bm{\pi}(\bm x)$ splits its probability equally between two classes (Appendix~\ref{app:prop_peaked}), and even then OT does not prefer it over the one-hot outputs.

Together, the two propositions expose a tension in OT training. Proposition~\ref{prop:frogner} is reassuring: the \emph{class} an OT-trained model predicts (its $\arg\max$) comes with a bound on the MAE, so OT is well suited to ordinal regression. Proposition~\ref{prop:peaked} sounds the warning: the \emph{full distribution} that minimizes the OT loss is generally not the calibrated $\bm{\pi}(\bm x)$ but a one-hot spike at the median. The peak thus sits in the right place, exactly where it helps the MAE, yet all probability mass piles onto it, leaving the model over-confident and miscalibrated. Put differently, OT is not a proper scoring rule~\citep{gneiting2007strictly}: unlike the Brier score, its risk is not minimized by reporting the true conditional probabilities.

The remedy follows directly: since OT already places the peak where we want it, we keep the loss and correct only the spread of probability mass around that peak. A calibration step that repairs this spread while leaving the mode untouched preserves accuracy and recalibrates only the probabilities. The next section introduces \mymethod, which realizes this idea.

\section{\mymethod}\label{sec:proposed}

\subsection{Rationale}  
Achieving unimodality by design provides a decisive advantage: every input is guaranteed to yield a unimodal probability distribution. While this principle underlies the mechanism of \citet{beckham2017unimodal}, our approach \mymethod\ advances it by decoupling the distribution’s \emph{mode} and \emph{scale} into two parameters $(\mu, \sigma)$. This separation offers finer control -- $\mu$ dictates where the peak lies, while $\sigma$ tunes how sharply or diffusely probability mass spreads, allowing the model to adapt its confidence structure with greater precision than a single-parameter formulation.  

For training, we move away from maximum likelihood estimation, whose objective is not cost-sensitive to the ordinal distance between classes. Instead, we optimize an \emph{OT loss}, which naturally respects the ordered structure of classes. To counter the aforementioned issue of OT producing poorly calibrated probabilities, we introduce a lightweight yet principled calibration step: by refining only the scale parameter $\sigma$ with BS as a surrogate loss, we preserve accuracy while aligning predicted probabilities with empirical frequencies.  

Taken together, these design choices form a tightly integrated mechanism that guarantees \emph{unimodality by construction}, and provides \emph{ordinal sensitivity through OT} and \emph{reliability via post-hoc calibration}. The result is probability estimates that combine theoretical rigor with practical reliability.  

\subsection{Unimodal Output Distribution Generation}
Inspired by POM, we utilize thresholds to define bins, so that the total mass inside each bin is the output probability of the corresponding class.
However, we observe that the lack of unimodality of POM can be fixed by modifying the CDF, letting the bins be of equal length and remain fixed during training. 

Therefore, instead of learning the thresholds, during training two input-dependent maps $\bm x\mapsto\mu, \bm x\mapsto\sigma$ are learned, where $\mu, \sigma$ are the location and scale parameters, respectively. Together, they define a truncated normal distribution $\mathcal{N}_{\text{trunc}}(\mu, \sigma^2, -1, 1)$ (a normal distribution that has the same density as the normal density on $\left[-1,1\right]$, normalized to have a unit integral, and is zero outside this interval), from which the output probabilities are derived.

Formally, we divide the range $\left[ -1, 1 \right]$ into $k$ equal bins similarly to~\citet{da2008unimodal}, where $k$ is the number of classes, defined by $-1=\alpha_0,\alpha_1,...,\alpha_k=1$,
so that $\alpha_{i} - \alpha_{i-1} = \frac{2}{k}$.
The probabilities are given by
\begin{align}
    {p}_i(\bm x) = \mathbb{P}(Y=i | \bm X=\bm x;\mu,\sigma) = \notag \\
    F_{\mu(\bm x),\sigma(\bm x)}(\alpha_i) -  F_{\mu(\bm x),\sigma(\bm x)}(\alpha_{i-1}),\label{eq:outputs}
\end{align}
where $F_{\mu,\sigma}(\cdot)$ is the $\mathcal{N}_{\text{trunc}}(\mu, \sigma^2, -1, 1)$ cumulative distribution function, and note that $\mu,\sigma$ are in  fact functions of the input instance $\bm x$. 

To compensate for the fact that the probability-generating mechanism depends on fewer parameters than POM (2 for the former, $d + k-1$ for the latter), the maps $\bm x\mapsto\mu,\bm x\mapsto\sigma$ are expressed via two deep neural networks (DNNs) which share a common backbone model, hence can represent a complex nonlinear relation.
Our proposed mechanism for generating unimodal output probabilities is depicted in Fig.~\ref{fig:proposed}. The following lemma, proved in Appendix~\ref{app:lemma},
establishes that the model output probabilities are indeed unimodal.
\begin{lemma}\label{lemma}
Let $\bm x\in \mathbb{R}^d$ be an input to the model, which is mapped to $\mu=\mu(\bm x), \sigma=\sigma(\bm x)$. Let $p_1,\ldots p_k$ be the model output probabilities, generated via Eq.~\eqref{eq:outputs}. Then $p_1,\ldots p_k$ define a unimodal multinomial random variable.
\end{lemma}

\begin{figure}[h]
\centering
\hspace{.0cm}
\begin{minipage}[c]{0.9\linewidth} 
 \centering
 \includegraphics[width=0.45\linewidth]{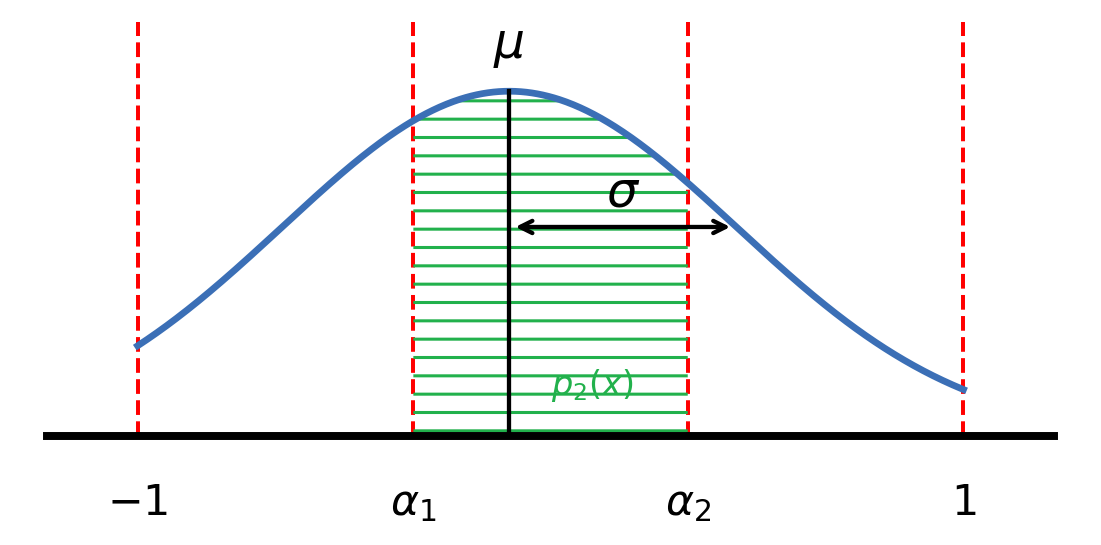}
 \caption{Generation of Unimodal Output Probabilities for $k=3$ Classes. An input $\bm x$ is mapped to a location $\mu$ and a scale $\sigma$, which together define a truncated normal distribution $\mathcal{N}_{\text{trunc}}(\mu, \sigma^2, -1, 1)$ on $[-1,1]$. The location $\mu$ sets the peak of the distribution (and hence the predicted class), while the scale $\sigma$ controls how widely the probability mass spreads around the peak. The interval $[-1,1]$ is divided into $k$ equal-length bins, one per class, and each output probability is the mass the distribution assigns to the corresponding bin; the green area is $p_2(\bm x) = \mathbb{P}(Y=2 \mid \bm X = \bm x)$.}
    \label{fig:proposed}
\end{minipage}
\end{figure}

\subsection{Accuracy-Preserving Calibration}\label{sec:acc-pres-calibration}
\mymethod\ introduces a retraining procedure for the mapping $\bm x \mapsto \sigma$ while preserving the already trained mapping $\bm x \mapsto \mu$. The learning of $\bm x \mapsto \sigma$ is done by minimizing the Brier Score loss in Eq.~\eqref{eq:brier}, which encourages well-calibrated probabilities and preserves the model accuracy. Since the mapping $\bm x \mapsto \sigma$ controls the decay of the generated probabilities and the mapping $\bm x \mapsto \mu$, which controls the mode, remains unchanged, the predicted class is not affected, although the probability output distribution is indeed modified, resulting in an accuracy-preserving calibration. That is, every metric computed from the predicted class, such as accuracy and MAE, is the same before and after calibration. We state it in the following lemma (proved in Appendix~\ref{app:lemma2}).
\begin{lemma}\label{lemma2}
Let \( \bm x \in \mathbb{R}^d \) be an input to the model, mapped to \(\mu = \mu(\bm x)\), \(\sigma_1 = \bm{\sigma_1}(\bm x)\). Let \(\sigma_2 = \bm{\sigma_2}(\bm x)\) be a re-trained mapping via minimization of loss using Eq.~\eqref{eq:brier}. Let \( p^{\sigma_1}_1, \ldots, p^{\sigma_1}_k \) and \( p^{\sigma_2}_1, \ldots, p^{\sigma_2}_k \) be the model output probabilities generated using \((\mu, \sigma_1)\) and \((\mu, \sigma_2)\), respectively, via Eq.~\eqref{eq:outputs}. Then:
\[\operatorname{argmax}_{1 \leq i \leq k} p^{\sigma_1}_i = \operatorname{argmax}_{1 \leq i \leq k} p^{\sigma_2}_i.\]
\end{lemma}
A tie in the argmax can occur when $\mu$ lies exactly on a threshold. Since the tied classes are the same for every $\sigma$, any fixed tie-breaking rule (we choose the lower class) gives the same predicted class under $\sigma_1$ and $\sigma_2$ (Appendix~\ref{app:lemma2}).

For $c(i,j)=|i-j|$, OT places the peak of the output at a median of $\bm{\pi}(\bm x)$ (Proposition~\ref{prop:peaked}), which minimizes the expected absolute error, whereas the mode of $\bm{\pi}(\bm x)$ maximizes the expected accuracy. The calibration keeps this peak fixed (Lemma~\ref{lemma2}), so when the median and the mode of $\bm{\pi}(\bm x)$ differ, the calibrated output cannot match $\bm{\pi}(\bm x)$ exactly, but it preserves the MAE-optimal prediction.

We adopt a two-stage scheme rather than a joint objective $\mathcal{L}_{\text{OT}} + \lambda\,\mathcal{L}_{\text{BS}}$, as the two losses act on $\sigma$ in opposing directions: the OT loss favors small $\sigma$, producing sharply peaked distributions, whereas the Brier Score favors larger $\sigma$, producing smoother and better-calibrated ones. Joint optimization is consequently sensitive to the weighting $\lambda$ and, in our experiments, underperformed the two-stage procedure.

\subsection{Training Procedure}\label{sec:training_proc}
To summarize, \mymethod's training process consists of two distinct phases, as detailed in Algorithms~\ref{alg:ot_training} and~\ref{alg:calibration}. In the first phase (Alg.~\ref{alg:ot_training}), the parameters $\bm\theta_{\mu}$ and $\bm\theta_{\sigma}$ of $\mu(\cdot)$ and $\sigma(\cdot)$, respectively, along with the backbone parameters $\bm\phi$, are jointly optimized using Gradient Descent to minimize the OT loss defined in Eq.~\eqref{eq:ot}.

In the second phase (Alg.~\ref{alg:calibration}), the parameters $\bm\theta_{\mu}$ and $\bm\phi$ are kept fixed, while $\bm\theta_{\sigma}$ is further optimized via Gradient Descent to minimize the BS defined in Eq.~\eqref{eq:brier}.

\begin{algorithm}[ht]
\caption{Optimal Transport-based Training}
\label{alg:ot_training}
\begin{algorithmic}[1]
\REQUIRE {Training data $\mathcal{D} = \{(\bm {x_i}, y_i)\}_{i=1}^N$, number of classes $k$, batch size $b$, number of epochs $T$}
\ENSURE Parameters $\bm\theta_{\mu}$, $\bm\theta_{\sigma}$ of $\mu(\cdot)$ and $\sigma(\cdot)$, respectively, and backbone parameters $\bm\phi$
\STATE Initialize parameters $\bm\theta_{\mu}$, $\bm\theta_{\sigma}$, $\bm\phi$
\FOR{epoch $t = 1$ to $T$}
    \FOR{each batch $\mathcal{B} \subseteq \mathcal{D}$ of size $b$}
        \STATE Compute $\mu_{\bm\phi,\bm\theta_{\mu}}(\bm {x_i})$ and $\sigma_{\bm\phi,\bm\theta_{\sigma}}(\bm {x_i})$ for all $\bm {x_i} \in \mathcal{B}$ and calculate $p(\bm {x_i})$ using Eq. \eqref{eq:outputs}
        \STATE Compute the loss
        
        $\mathcal{L}_{\text{OT}}(\mathcal{B}) = \frac{1}{b} \sum_{(\bm {x_i}, y_i) \in \mathcal{B}} \text{OT}(p(\bm {x_i}), y_i)$ using Eq. \eqref{eq:ot}
        \STATE Update $\bm\theta_{\mu}$, $\bm\theta_{\sigma}$, $\bm\phi$ via Gradient Descent
    \ENDFOR
\ENDFOR
\STATE Return $\bm\theta_{\mu}$, $\bm\theta_{\sigma}$, $\bm\phi$
\end{algorithmic}
\end{algorithm}

\begin{algorithm}[ht]
\caption{Accuracy-Preserving Calibration}
\label{alg:calibration}
\begin{algorithmic}[1]
\REQUIRE Training data $\mathcal{D} = \{(\bm {x_i}, y_i)\}_{i=1}^N$, validation data $\mathcal{D}_{\text{val}}$, number of classes $k$, batch size $b$, number of epochs $T$, parameters $\bm\theta_{\mu}$ of $\mu(\cdot)$ and backbone parameters $\bm\phi$
\ENSURE Parameters $\bm\theta_{\sigma}$ of $\sigma(\cdot)$
\FOR{epoch $t = 1$ to $T$}
    \FOR{each batch $\mathcal{B} \subseteq \mathcal{D}$ of size $b$}
        \STATE Compute $\mu_{\bm\phi,\bm\theta_{\mu}}(\bm {x_i})$ and $\sigma_{\bm\phi,\bm\theta_{\sigma}}(\bm {x_i})$ for all $\bm {x_i} \in \mathcal{B}$ and calculate $p(\bm {x_i})$ using Eq.~\eqref{eq:outputs}
        \STATE Compute the loss
        
        $\mathcal{L}_{\text{BS}}(\mathcal{B}) = \frac{1}{b} \sum_{(\bm {x_i}, y_i) \in \mathcal{B}} \text{BS(}p(\bm {x_i}), y_i)$ using Eq.~\eqref{eq:brier}
        \STATE Update \textbf{only} $\bm\theta_{\sigma}$ via Gradient Descent
    \ENDFOR
    \STATE Compute the ECE on $\mathcal{D}_{\text{val}}$ and keep $\bm\theta_{\sigma}$ if it is the lowest so far
\ENDFOR
\STATE Return the kept $\bm\theta_{\sigma}$
\end{algorithmic}
\end{algorithm}

\section{Experimental Results}\label{sec:experiments}
\begin{table*}[h!]
\caption{Performance of Various Methods on Real-World Datasets (Mean $\pm$ Std).}
  \begin{center}
  \label{tab:real_results}
  \centering
  \resizebox{1\linewidth}{!}{
    \begin{tabular}{lccccccc}
    \toprule
      \bf Dataset & \bf Method & \bf MAE $\downarrow$ & \bf OOA $\uparrow$ & \bf Spearman $\uparrow$ & \bf QWK $\uparrow$ & \bf \% Unimodal $\uparrow$ & \bf ECE ($b=10$) $\downarrow$ \\
      \midrule
      \multirow{5}{*}{Adience}
      & Beckham and Pal & .50 $\pm$ .06 & .93 $\pm$ .01 & \textbf{.90 $\pm$ .01} & \textbf{.91 $\pm$ .02} & \textbf{1 $\pm$ 0} & .23 $\pm$ .05 \\
      & Liu et al. & .47 $\pm$ .05 & .94 $\pm$ .01 & .89 $\pm$ .02 & .90 $\pm$ .02 & .47 $\pm$ .04 & .21 $\pm$ .03 \\
      & DLDL & .49 $\pm$ .06 & .93 $\pm$ .01 & .88 $\pm$ .02 & .89 $\pm$ .03 & .62 $\pm$ .08 & .42 $\pm$ .04 \\
      & SORD & .47 $\pm$ .06 & .94 $\pm$ .01 & .89 $\pm$ .02 & .90 $\pm$ .02 & .99 $\pm$ .003 & .14 $\pm$ .03 \\
      & POM & .48 $\pm$ .06 & .94 $\pm$ .01 & .89 $\pm$ .03 & \textbf{.91 $\pm$ .03} & .81 $\pm$ .04 & .32 $\pm$ .04 \\
      & UnimodalNet & .49 $\pm$ .06 & .93 $\pm$ .01 & .88 $\pm$ .02 & .90 $\pm$ .03 & \textbf{1 $\pm$ 0} & .34 $\pm$ .04 \\
      & CORN & .52 $\pm$ .07 & -- & -- & -- & -- & -- \\
      & ORCU & \textbf{.45 $\pm$ .06} & \textbf{.95 $\pm$ .01} & \textbf{.90 $\pm$ .02} & \textbf{.91 $\pm$ .03} & \textbf{1 $\pm$ 0} & \textbf{.06 $\pm$ .01} \\
      & \mymethod\ & .46 $\pm$ .05 & \textbf{.95 $\pm$ .01} & \textbf{.90 $\pm$ .02} & \textbf{.91 $\pm$ .02} & \textbf{1 $\pm$ 0} & .07 $\pm$ .03 \\
      \midrule
      \multirow{5}{*}{Retina MNIST}
      & Beckham and Pal & .80 $\pm$ .02 & .79 $\pm$ .01 & .58 $\pm$ .02 & .55 $\pm$ .02 & \textbf{1 $\pm$ 0} & .17 $\pm$ .01 \\
      & Liu et al. & .68 $\pm$ .02 & \textbf{.82 $\pm$ .01} & \textbf{.61 $\pm$ .02} & .58 $\pm$ .02 & .72 $\pm$ .03 & .27 $\pm$ .01 \\
      & DLDL & .72 $\pm$ .02 & .81 $\pm$ .01 & .59 $\pm$ .02 & .58 $\pm$ .01 & .98 $\pm$ .01 & .29 $\pm$ .01 \\
      & SORD & .75 $\pm$ .02 & .78 $\pm$ .01 & .58 $\pm$ .01 & .57 $\pm$ .01 & .87 $\pm$ .03 & .11 $\pm$ .01 \\
      & POM & .83 $\pm$ .02 & .76 $\pm$ .01 & .53 $\pm$ .02 & .53 $\pm$ .02 & .43 $\pm$ .03 & .17 $\pm$ .01 \\
      & UnimodalNet & .74 $\pm$ .02 & .80 $\pm$ .01 & .59 $\pm$ .01 & .58 $\pm$ .01 & \textbf{1 $\pm$ 0} & .14 $\pm$ .01 \\
      & CORN & .76 $\pm$ .02 & -- & -- & -- & -- & -- \\
      & ORCU & .69 $\pm$ .02 & \textbf{.83 $\pm$ .02} & \textbf{.62 $\pm$ .02} & \textbf{.59 $\pm$ .02} & .99 $\pm$ .01 & .22 $\pm$ .01 \\
      & \mymethod\ & \textbf{.67 $\pm$ .01} & .82 $\pm$ .01 & .61 $\pm$ .01 & \textbf{.59 $\pm$ .01} & \textbf{1 $\pm$ 0} & \textbf{.06 $\pm$ .01} \\
      \midrule
      \multirow{5}{*}{FG-NET}
      & Beckham and Pal & .44 $\pm$ .06 & .95 $\pm$ .03 & .80 $\pm$ .04 & .79 $\pm$ .03 & \textbf{1 $\pm$ 0} & .16 $\pm$ .02 \\
      & Liu et al. & .32 $\pm$ .08 & .96 $\pm$ .02 & .86 $\pm$ .03 & .84 $\pm$ .04 & .01 $\pm$ .01 & .08 $\pm$ .02 \\
      & DLDL & .40 $\pm$ .09 & .96 $\pm$ .02 & .81 $\pm$ .03 & .81 $\pm$ .03 & .12 $\pm$ .04 & .49 $\pm$ .06 \\
      & SORD & .36 $\pm$ .08 & .97 $\pm$ .02 & .84 $\pm$ .05 & .82 $\pm$ .04 & .99 $\pm$ .01 & .26 $\pm$ .05 \\
      & POM & .33 $\pm$ .06 & .97 $\pm$ .02 & .84 $\pm$ .04 & .85 $\pm$ .04 & .41 $\pm$ .06 & .21 $\pm$ .03 \\
      & UnimodalNet & .36 $\pm$ .07 & .97 $\pm$ .01 & .84 $\pm$ .02 & .84 $\pm$ .03 & \textbf{1 $\pm$ 0} & .25 $\pm$ .04 \\
      & CORN & .34 $\pm$ .07 & -- & -- & -- & -- & -- \\
      & ORCU & .33 $\pm$ .07 & .98 $\pm$ .03 & .85 $\pm$ .03 & .86 $\pm$ .04 & \textbf{1 $\pm$ 0} & .11 $\pm$ .02 \\
      & \mymethod\ & \textbf{.31 $\pm$ .08} & \textbf{.99 $\pm$ .02} & \textbf{.87 $\pm$ .03} & \textbf{.88 $\pm$ .01} & \textbf{1 $\pm$ 0} & \textbf{.07 $\pm$ .02} \\
      \midrule
      \multirow{5}{*}{AAF}
      & Beckham and Pal & .61 $\pm$ .13 & .91 $\pm$ .05 & .81 $\pm$ .03 & .80 $\pm$ .05 & \textbf{1 $\pm$ 0} & .16 $\pm$ .04 \\
      & Liu et al. & .43 $\pm$ .01 & \textbf{.97 $\pm$ .005} & .82 $\pm$ .01 & \textbf{.85 $\pm$ .01} & .7 $\pm$ .17 & .22 $\pm$ .01 \\
      & DLDL & .54 $\pm$ .02 & .95 $\pm$ .01 & .77 $\pm$ .01 & .77 $\pm$ .02 & .95 $\pm$ .02 & .32 $\pm$ .02 \\
      & SORD & .44 $\pm$ .02 & .96 $\pm$ .01 & .82 $\pm$ .01 & .84 $\pm$ .01 & \textbf{1 $\pm$ 0} & .14 $\pm$ .02 \\
      & POM & .45 $\pm$ .01 & .96 $\pm$ .01 & .80 $\pm$ .01 & .83 $\pm$ .01 & .48 $\pm$ .07 & .28 $\pm$ .02 \\
      & UnimodalNet & .45 $\pm$ .01 & .96 $\pm$ .01 & .80 $\pm$ .01 & .83 $\pm$ .01 & \textbf{1 $\pm$ 0} & .30 $\pm$ .01 \\
      & CORN & .46 $\pm$ .01 & -- & -- & -- & -- & -- \\
      & ORCU & .44 $\pm$ .02 & .96 $\pm$ .005 & .82 $\pm$ .01 & .84 $\pm$ .01 & \textbf{1 $\pm$ 0} & .04 $\pm$ .02 \\
      & \mymethod\ & \textbf{.42 $\pm$ .01} & \textbf{.97 $\pm$ .005} & \textbf{.83 $\pm$ .01} & \textbf{.85 $\pm$ .005} & \textbf{1 $\pm$ 0} & \textbf{.03 $\pm$ .01} \\
      \midrule
      \multirow{5}{*}{SCUT-FBP5500}
      & Beckham and Pal & .62 $\pm$ .12 & .92 $\pm$ .04 & .84 $\pm$ .02 & .81 $\pm$ .05 & \textbf{1 $\pm$ 0} & .19 $\pm$ .08 \\
      & Liu et al. & .54 $\pm$ .03 & .95 $\pm$ .01 & .83 $\pm$ .01 & .82 $\pm$ .01 & .18 $\pm$ .14 & .27 $\pm$ .02 \\
      & DLDL & .68 $\pm$ .05 & .90 $\pm$ .01 & .79 $\pm$ .02 & .73 $\pm$ .02 & .86 $\pm$ .08 & .28 $\pm$ .04 \\
      & SORD & .57 $\pm$ .03 & .94 $\pm$ .01 & .83 $\pm$ .01 & .81 $\pm$ .01 & .99 $\pm$ .005 & .09 $\pm$ .02 \\
      & POM & .53 $\pm$ .03 & .95 $\pm$ .01 & .83 $\pm$ .01 & .83 $\pm$ .01 & .28 $\pm$ .04 & .33 $\pm$ .03 \\
      & UnimodalNet & .52 $\pm$ .02 & .95 $\pm$ .01 & .82 $\pm$ .01 & .83 $\pm$ .01 & \textbf{1 $\pm$ 0} & .35 $\pm$ .01 \\
      & CORN & .58 $\pm$ .03 & -- & -- & -- & -- & -- \\
      & ORCU & .52 $\pm$ .04 & .95 $\pm$ .01 & .83 $\pm$ .01 & .83 $\pm$ .02 & \textbf{1 $\pm$ 0} & \textbf{.05 $\pm$ .01} \\
      & \mymethod\ & \textbf{.47 $\pm$ .02} & \textbf{.96 $\pm$ .01} & \textbf{.85 $\pm$ .01} & \textbf{.85 $\pm$ .01} & \textbf{1 $\pm$ 0} & .06 $\pm$ .02 \\
      \midrule
      \multirow{5}{*}{EVA}
      & Beckham and Pal & .61 $\pm$ .03 & .93 $\pm$ .01 & \textbf{.60 $\pm$ .01} & \textbf{.60 $\pm$ .02} & \textbf{1 $\pm$ 0} & .11 $\pm$ .01 \\
      & Liu et al. & .65 $\pm$ .02 & .91 $\pm$ .02 & .53 $\pm$ .01 & .52 $\pm$ .02 & .72 $\pm$ .05 & .31 $\pm$ .01 \\
      & DLDL & .66 $\pm$ .03 & .91 $\pm$ .01 & .53 $\pm$ .02 & .52 $\pm$ .02 & .98 $\pm$ .01 & .20 $\pm$ .01 \\
      & SORD & .60 $\pm$ .02 & .93 $\pm$ .01 & .58 $\pm$ .02 & .57 $\pm$ .02 & \textbf{1 $\pm$ 0} & \textbf{.07 $\pm$ .02} \\
      & POM & .65 $\pm$ .03 & .91 $\pm$ .01 & .53 $\pm$ .02 & .53 $\pm$ .03 & .89 $\pm$ .02 & .45 $\pm$ .02 \\
      & UnimodalNet & .66 $\pm$ .03 & .91 $\pm$ .01 & .52 $\pm$ .02 & .52 $\pm$ .02 & \textbf{1 $\pm$ 0} & .45 $\pm$ .02 \\
      & CORN & .67 $\pm$ .02 & -- & -- & -- & -- & -- \\
      & ORCU & .62 $\pm$ .02 & .93 $\pm$ .01 & .55 $\pm$ .02 & .55 $\pm$ .02 & \textbf{1 $\pm$ 0} & .09 $\pm$ .02 \\
      & \mymethod\ & \textbf{.57 $\pm$ .01} & \textbf{.94 $\pm$ .005} & \textbf{.6 $\pm$ .01} & .58 $\pm$ .01 & \textbf{1 $\pm$ 0} & .08 $\pm$ .02 \\
      \bottomrule
    \end{tabular}
    }
    \end{center}
\end{table*}
\subsection{Datasets}
We evaluate \mymethod\ on six real-world benchmark image datasets, involving various ordinal regression tasks: age estimation (Adience~\citep{eidinger2014age}, FG-Net~\citep{fu2014interestingness}, AAF~\citep{cheng2019exploiting}), facial beauty prediction (SCUT-FBP5500~\citep{liang2018scut}), biomedical image classification (Retina-MNIST~\citep{yang2023medmnist}), image aesthetics estimation (EVA~\citep{kang2020eva}). In addition to these image benchmarks, we evaluate \mymethod\ on the Fireman tabular dataset (16 ordinal classes) to assess its performance beyond the image domain. A more detailed description, with sampled images, of the datasets appears in Appendix~\ref{app:datasets}.

\subsection{Benchmarks}

We compare \mymethod\ to eight recently presented approaches for deep ordinal regression, with unimodal output probabilities and to a deep learning approach of POM: 
\begin{itemize}[topsep=1pt,itemsep=1pt]
    \item DLDL~\citep{gao2017deep}, an approach utilizing soft labels, generated using squared exponentially decaying distributions, trained using Kullback-Leibler divergence minimization (equivalent to cross-entropy minimization).
    \item SORD~\citep{diaz2019soft}, an approach utilizing soft labels, generated using linear exponentially decaying distributions, trained using Kullback-Leibler divergence minimization.
    \item \citet{beckham2017unimodal}, an architecture-based approach in which unimodal output probabilities are generated using the binomial distribution (single learned parameter), trained using OT loss.
    \item \citet{liu2019unimodal}, an approach utilizing soft labels, created as a mixture of Dirac, uniform, and linear exponentially decaying distributions, trained using OT loss.
    \item POM~\citep{mccullagh1980regression}, a variant of the POM, incorporating a deep learning model with a POM layer integrated on top, trained using cross-entropy loss.
    \item UnimodalNet~\citep{cardoso2023unimodal}, a non-parametric architecture-based approach for unimodality, trained using cross-entropy loss.
    \item CORN~\citep{shi2023deep}, a method ensuring rank-consistent ordinal regression by modeling conditional probabilities over binary classification tasks, trained on conditional data subsets and using the probability chain rule, while avoiding restrictive weight-sharing constraints. CORN predicts the class by thresholding its cumulative probabilities $\mathbb{P}(Y>j\mid\bm x)$ at $0.5$. Class probabilities can be recovered from them, but CORN may predict a class other than the most probable one, so metrics computed from these probabilities would not reflect its predictions. Following its original evaluation protocol, we therefore report only the MAE.
    \item ORCU \citep{kim2025calibrationordinalregressionnetworks}, a loss function that jointly promotes unimodality and well-calibrated confidence estimates via soft ordinal encoding and an ordinal-aware regularization term.
\end{itemize}
To perform a fair comparison, we implemented all methods, using the same image transformations, backbone CNN and training procedures, so that the methods differ only in their output layer architectures and loss functions. We performed 5 independent trials, using the same train-validation-test splits for all methods. In each trial, both phases of \mymethod\ are trained on the training split, the validation split is used only to select the calibration epoch with the lowest ECE, and the test split is used only for the final evaluation. Appendix~\ref{app:heldout} repeats the calibration on a held-out set that the backbone never sees. Additional technical details can be found in Appendix~\ref{app:details}.

\subsection{Evaluation Metrics}
We report several common evaluation metrics for ordinal regression: MAE \citep{baccianella2009evaluation}, One-Off Accuracy (OOA) \citep{elkarazle2022facial}, Spearman correlation \citep{spearman1961proof}, Quadratic Weighted Kappa (QWK) \citep{cohen1968weighted}, and the percentage of test examples with unimodal output probabilities. 

In addition, we evaluate the model's probability calibration using the well-known Expected Calibration Error (ECE) \citep{guo2017calibration}.
ECE quantifies the discrepancy between predicted probabilities and actual outcomes, measuring how well the predicted probabilities of a model align with the true likelihood of the predicted events. To compute ECE, the $[0,1]$ interval is first divided into a set of $b$ equal-length bins. ECE is defined as:
$
ECE = \sum_{i=1}^{b} \frac{|B_i|}{|X|} |\text{Acc}(B_i) - \text{Conf}(B_i)| ,\label{eq:ece} \notag
$
where $b$ is the number of probability bins (in all experiments $b=10$),
$\text{Acc}(B_i)$ is the empirical accuracy in bin $B_i$ and
$\text{Conf}(B_i)$ is the average predicted probability in bin $B_i$.
An ECE of $0$ indicates perfect calibration, while higher values signify miscalibration, with the model being over-confident or under-confident.

\subsection{Results}
Table~\ref{tab:real_results} shows the test results of each method on the six image benchmark datasets.
As can be seen, \mymethod\ performs at least on par and often better than the compared baselines, in a fairly consistent manner, across the various datasets and evaluation metrics. In terms of MAE, \mymethod\ achieves the lowest or near-lowest error on all datasets; its key advantage is jointly delivering better-calibrated and guaranteed-unimodal probabilities, which no baseline provides simultaneously.
In addition, observe that only \mymethod, UnimodalNet, ORCU and \citet{beckham2017unimodal} output consistently unimodal probabilities, while the other baselines, trained using soft targets, do not always output unimodal probabilities. Yet, unlike UnimodalNet and \citet{beckham2017unimodal}, which tend to produce poorly calibrated probability estimates, \mymethod\ consistently produces better-calibrated probability estimates, where on most of the datasets, \mymethod\ outperforms all baselines, while on the other datasets, the difference from ORCU is negligible. To sum up the results, \mymethod\ produces unimodal probabilities with improved calibration without compromising accuracy.  Additional experiments are presented in Appendix~\ref{app:additional_experiments}.

\paragraph{Tabular Data} Beyond image data, Table~\ref{tab:fireman} reports results on the Fireman tabular dataset (16 ordinal classes). \mymethod\ attains MAE and calibration on par with the best baseline while guaranteeing unimodality. UnimodalNet is competitive on this dataset, but its calibration degrades considerably on the image benchmarks (Table~\ref{tab:real_results}), whereas \mymethod\ remains consistently strong across domains.

\begin{table}[h]
\caption{Performance on the Fireman Tabular Dataset (Mean $\pm$ Std).}
\label{tab:fireman}
\centering
\resizebox{.8\linewidth}{!}{
\begin{tabular}{lcccccc}
\toprule
\bf Method & \bf MAE $\downarrow$ & \bf OOA $\uparrow$ & \bf Spearman $\uparrow$ & \bf QWK $\uparrow$ & \bf \% Unimodal $\uparrow$ & \bf ECE ($b=10$) $\downarrow$ \\
\midrule
Beckham and Pal & .84 $\pm$ .02 & .81 $\pm$ .01 & \textbf{.97 $\pm$ .003} & \textbf{.97 $\pm$ .002} & \textbf{1 $\pm$ 0} & .09 $\pm$ .01 \\
Liu et al. & 1.36 $\pm$ .05 & .62 $\pm$ .04 & .92 $\pm$ .001 & .92 $\pm$ .001 & .01 $\pm$ .01 & .45 $\pm$ .03 \\
SORD & 1.01 $\pm$ .01 & .76 $\pm$ .001 & .95 $\pm$ .003 & .95 $\pm$ .004 & .93 $\pm$ .03 & .17 $\pm$ .00 \\
POM & .77 $\pm$ .002 & .85 $\pm$ .001 & \textbf{.97 $\pm$ .001} & \textbf{.97 $\pm$ .001} & .01 $\pm$ .005 & .08 $\pm$ .001 \\
UnimodalNet & \textbf{.74 $\pm$ .01} & \textbf{.86 $\pm$ .003} & \textbf{.97 $\pm$ .002} & \textbf{.97 $\pm$ .00} & \textbf{1 $\pm$ 0} & \textbf{.06 $\pm$ .005} \\
CORN & .76 $\pm$ .01 & -- & -- & -- & -- & -- \\
ORCU & .84 $\pm$ .01 & .81 $\pm$ .01 & \textbf{.97 $\pm$ .002} & \textbf{.97 $\pm$ .003} & \textbf{1 $\pm$ 0} & .22 $\pm$ .003 \\
\mymethod\ & .75 $\pm$ .04 & .84 $\pm$ .02 & \textbf{.97 $\pm$ .003} & \textbf{.97 $\pm$ .002} & \textbf{1 $\pm$ 0} & \textbf{.06 $\pm$ .01} \\
\bottomrule
\end{tabular}}
\end{table}

\subsection{Ablation Study}

\begin{figure}[t]
    \centering
    \includegraphics[width=0.9\linewidth]{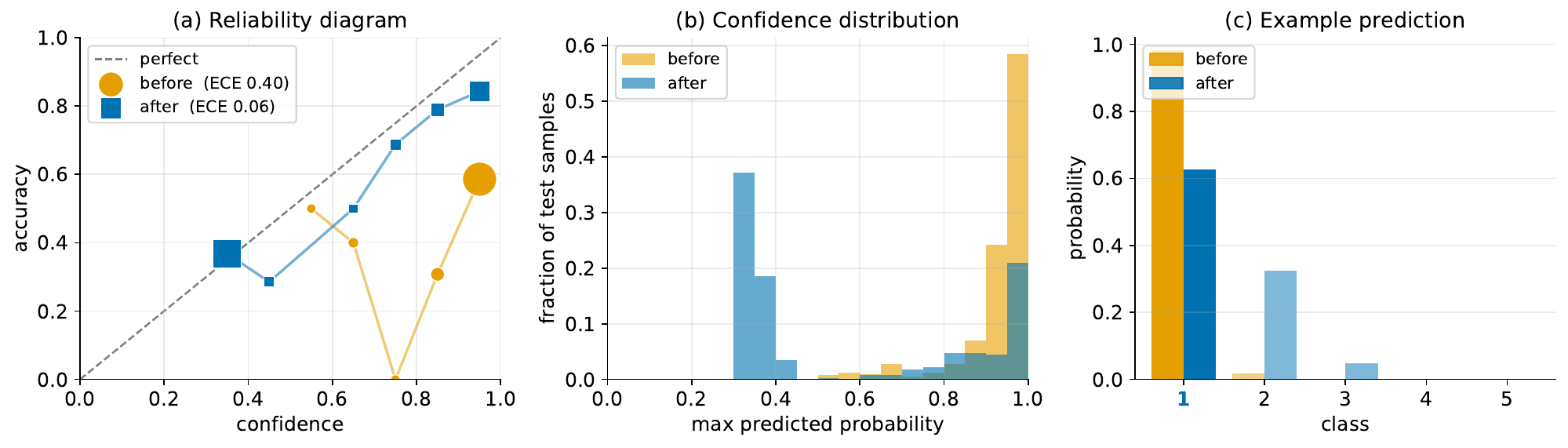}
    \caption{Accuracy-preserving $\sigma$-scaling on Retina MNIST, which preserves the predicted
    mode and thus MAE. \textbf{(a)}~Reliability diagram (marker size $\propto$ bin count): OT is
    overconfident (below the diagonal), while $\sigma$-scaling tracks the diagonal.
    \textbf{(b)}~Distribution of the maximum predicted probability: OT concentrates mass near~$1$;
    $\sigma$-scaling spreads it to reflect uncertainty. \textbf{(c)}~Example prediction (true class
    opaque): peaked under OT, smoothed by $\sigma$-scaling while preserving the mode.}
    \label{fig:reliability}
\end{figure}

\paragraph{Calibration} We evaluated the effect of the calibration phase on ECE. As shown in Table~\ref{tab:calibration}, removing the calibration phase increases ECE, indicating that the model's outputs are not well-calibrated due to the OT properties discussed earlier. This highlights the importance of incorporating the calibration step to accurately reflect the model's confidence in its predictions. Figure~\ref{fig:reliability} illustrates this on Retina MNIST: OT yields overconfident, over-peaked predictions, whereas $\sigma$-scaling aligns confidence with accuracy and spreads the distribution while leaving the mode (and thus MAE) unchanged. Appendix~\ref{app:calib_metrics} reports further calibration metrics and reliability diagrams for all six datasets.

\paragraph{Temperature Scaling} A widely used method for post-hoc calibration is global Temperature Scaling (TS)~\citep{guo2017calibration}, which rescales the logits of the trained model with a single learned temperature. Table~\ref{tab:ts_comparison} compares TS with our $\sigma$-scaling (Sec.~\ref{sec:acc-pres-calibration}) across six image datasets. Although TS can improve calibration, our $\sigma$-scaling attains lower or competitive ECE, as it adapts a per-instance scale of the unimodal truncated-normal output rather than applying a single global temperature. Appendix~\ref{app:heldout} extends this comparison to adaptive temperature scaling on a held-out calibration set.

\begin{table}[H]
    \centering
    \begin{minipage}[t]{0.38\textwidth}
        \centering
        \caption{Effect of Calibration on ECE}
        \label{tab:calibration}
        \vskip 0.5ex 
        \resizebox{1.0\linewidth}{!}{%
        \begin{tabular}{ccc} 
            \toprule
            \bf Dataset & \bf Calibration & \bf ECE ($b=10$) $\downarrow$ \\ 
            \midrule
            \multirow{2}{*}{Retina MNIST}
            & \cmark & \textbf{.06 $\pm$ .01} \\
            & \xmark  & .38 $\pm$ .01 \\
            \midrule
            \multirow{2}{*}{Adience} 
            & \cmark & \textbf{.07 $\pm$ .03} \\
            & \xmark  & .18 $\pm$ .03 \\
            \midrule
            \multirow{2}{*}{AAF}
            & \cmark & \textbf{.03 $\pm$ .01} \\
            & \xmark  & .28 $\pm$ .01 \\
            \midrule
            \multirow{2}{*}{EVA} 
            & \cmark & \textbf{.08 $\pm$ .02} \\
            & \xmark  & .32 $\pm$ .02 \\
            \bottomrule
        \end{tabular}%
        }
    \end{minipage}
    \hfill 
    \begin{minipage}[t]{0.58\textwidth}
        \centering
        \caption{ECE of our model under the accuracy-preserving $\sigma$-scaling vs.\ global Temperature Scaling (TS), across all six image datasets. Lower is better; best per dataset in bold.}
        \label{tab:ts_comparison}
        \vskip 0.5ex
        \resizebox{1.0\linewidth}{!}{%
        \begin{tabular}{lcc}
            \toprule
            \bf Dataset & \bf $\sigma$-scaling (ours) ECE $\downarrow$ & \bf Temperature Scaling ECE $\downarrow$ \\
            \midrule
            Adience      & \textbf{.07 $\pm$ .03} & .17 $\pm$ .05 \\
            Retina MNIST & \textbf{.06 $\pm$ .01} & .18 $\pm$ .01 \\
            FG-NET       & \textbf{.07 $\pm$ .02} & .10 $\pm$ .04 \\
            AAF          & \textbf{.03 $\pm$ .01} & .04 $\pm$ .01 \\
            SCUT-FBP5500 & .06 $\pm$ .02          & \textbf{.03 $\pm$ .01} \\
            EVA          & \textbf{.08 $\pm$ .02} & .10 $\pm$ .02 \\
            \bottomrule
        \end{tabular}%
        }
    \end{minipage}
\end{table}

\paragraph{Optimal Transport} We compared \mymethod\ trained with cross-entropy vs.\ OT loss across five datasets. Table~\ref{tab:ot_ablation} shows that OT achieves lower or comparable MAE, validating its suitability for ordinal tasks where class order matters.

\begin{table}[H]
    \caption{Comparison of OT and Cross-Entropy Loss}
    \begin{center}
    \label{tab:ot_ablation}
    \resizebox{0.4\linewidth}{!}{%
    \begin{tabular}{lcc}
        \toprule
        \bf Dataset & \bf OT MAE $\downarrow$ & \bf CE MAE $\downarrow$ \\
        \midrule
        Adience     & \textbf{.46 $\pm$ .05} & .47 $\pm$ .06 \\
        AAF         & .42 $\pm$ .01 & .42 $\pm$ .01 \\
        EVA         & \textbf{.57 $\pm$ .02} & .60 $\pm$ .05 \\
        FG-NET      & .31 $\pm$ .08 & .31 $\pm$ .06 \\
        RetinaMNIST & \textbf{.67 $\pm$ .01} & .87 $\pm$ .10 \\
        \bottomrule
    \end{tabular}%
    }
    \end{center}
\end{table}

\section{Conclusion}\label{sec:Conclusion}
In this manuscript, we identify several issues with current deep ordinal regression methods, notably OT's tendency toward poor calibration.
We therefore presented \mymethod, an approach for deep ordinal regression, inspired by the proportional odds model. \mymethod\ utilizes an architectural mechanism for the generation of unimodal output probabilities, trained using an OT objective and calibrated by an accuracy-preserving calibration process which encourages uncertainty awareness. 
While performing on par with and often better than other recent approaches, the presented method enjoys the benefits of {\em guaranteed} unimodal and empirically better-calibrated output probabilities.

\paragraph{Limitations} \mymethod\ targets ordinal tasks where unimodality is a meaningful inductive bias. In domains where the true label distribution is genuinely multi-modal or concentrated at the extremes (e.g., certain rating tasks), enforcing unimodality may be inappropriate. Moreover, the truncated-normal parameterization defines a restricted family of unimodal distributions: it captures symmetric and moderately skewed shapes, but may not represent strong skewness, sharp cut-offs, or heavy-tailed asymmetric patterns. Extending the approach to richer families, such as mixtures or asymmetric parameterizations, is a natural direction for future work.

\section*{Broader Impact Statement}
Ordinal regression models often serve as scoring systems in high-stakes settings such as medical grading or credit scoring, where biased or overconfident scores can cause harm. The labels in such settings are often subjective. In our benchmarks, for example, age and facial beauty ratings may reflect cultural and demographic biases and come from demographically imbalanced data. Like any supervised model, \mymethod\ learns these biases from its training labels, and enforcing unimodality may further hide real disagreement between raters. In addition, although \mymethod\ improves calibration on benchmark test sets, this does not establish reliability under demographic or distribution shift. A model can be well calibrated on average yet over- or under-confident for some subgroups, and in medical grading such overconfidence can affect treatment decisions. We therefore recommend evaluating accuracy and calibration per subgroup when demographic attributes are available, auditing for fairness, and keeping human oversight in consequential decisions.

\bibliographystyle{tmlr}
\bibliography{main}

\newpage
\appendix
\section{Proofs of Lemmas}

\subsection{Proof of Lemma 1}\label{app:lemma}
\begin{proof}
Let $p_i, p_{i+1}$ be the output probabilities of two adjacent classes, and let $-1=\alpha_0,\ldots, \alpha_k=1$ be the thresholds. 
We will show that (i) if $\mu \le \alpha_{i-1}$ then $p_i \ge p_{i+1}$. A symmetric argument will then imply that if $\mu \ge \alpha_{i+1}$ then $p_{i+1} \ge p_{i}$. (ii) if $\mu \in (\alpha_{i-1}, \alpha_{i})$ then $p_i > p_{i+1}$, whenever the latter exists. Similarly, this would imply that $p_i > p_{i-1}$. Together, (i) and (ii) will prove the statement of the lemma.

Denote by $f$ the density of the $\mathcal{N}_{\text{trunc}}(\mu, \sigma^2, -1, 1)$ distribution. To prove (i) observe that $p_i > \frac{2f(\alpha_{i})}{k} > p_{i+1}$.

To prove (ii), divide the $i$-th bin into two sub-bins $B_{i, 1}, B_{i, 2}$, of lengths $a=\mu-\alpha_{i-1}$ and $b=\alpha_i-\mu$, respectively. Similarly, divide the $(i+1)$-th bin into two sub-bins $B_{i+1, 1}, B_{i+1, 2}$ of lengths $b$ and $a$, respectively.
Then from (i) 
\begin{equation}
    \int_{B_{i, 2}}f(x)dx > \int_{B_{i+1, 1}}f(x)dx. \label{eq:b1}
\end{equation}
In addition, observe that
\begin{align}
\int_{B_{i, 1}}f(x)dx &= \int_0^af(\mu + x)dx\notag\\ 
&> \int_0^af(\mu + 2b + x)dx\notag\\
&=\int_{B_{i+1, 2}}f(x)dx.\label{eq:b2}
\end{align}
Adding Equations~\eqref{eq:b1} and~\eqref{eq:b2}, we obtain ${p}_i > {p}_{i+1}$. Apart from just being unimodal, we also proved that if $\mu \in (\alpha_{i-1}, \alpha_{i})$ then class $i$ is the predicted class by the model.

\end{proof}

\subsection{Proof of Lemma 2}\label{app:lemma2}

\begin{proof}
Let \(-1 = \alpha_0 < \alpha_1 < \ldots < \alpha_k = 1\) be the thresholds. In the proof of Lemma \ref{lemma}, we demonstrated that for any \(i \in \{1, \ldots, k\}\), if \(\mu \in (\alpha_{i-1}, \alpha_i)\), then class \(i\) is the predicted class by the model.

Given that the two sets of parameters of the truncated normal distribution, \((\mu, \sigma^2_1)\) and \((\mu, \sigma^2_2)\) share the same mean \(\mu\) and the thresholds \(\alpha_0, \ldots, \alpha_k\) are constant, the predicted class \(i\) remains the same for both sets of parameters regardless of the variances \(\sigma_1^2\) and \(\sigma_2^2\). It remains to consider ties. If $\mu\in(\alpha_{i-1},\alpha_i)$, the proof of Lemma~\ref{lemma} shows that class $i$ has strictly the highest probability, so no tie can occur. If $\mu=\alpha_i$ for some $1\le i\le k-1$, the bins of classes $i$ and $i+1$ have equal width and are symmetric around $\mu$, so these two classes have equal probability, and by the proof of Lemma~\ref{lemma} every other class has a strictly lower one. Hence the tie is between the same two classes for every $\sigma$, and any fixed tie-breaking rule (we choose the lower class) selects the same class under $\sigma_1$ and $\sigma_2$.
\end{proof}

\subsection{Proof of Proposition~\ref{prop:peaked}}\label{app:prop_peaked}
\begin{proof}
Fix an input $\bm x$ and write $\bm{\pi}=\bm{\pi}(\bm x)$. We prove the claim for an arbitrary cost function $c$.

\textbf{Step 1 (the expected OT loss is linear).} Since $\bm{e_Y}$ is a Dirac on $Y$, Eq.~\eqref{eq:ot} gives $\text{OT}(\bm p,\bm{e_Y})=\sum_i p_i\,c(i,Y)$ for every realization of $Y$. Taking the expectation over $Y\sim\bm{\pi}$ and exchanging the finite sum with the expectation,
\[
R(\bm p)=\sum_i p_i\,\bar c_i,\qquad \bar c_i:=\mathbb{E}_{Y|\bm X}\!\left[c(i,Y)\mid\bm x\right],
\]
so $R$ is linear in $\bm p$, where $\bar c_i$ is the expected cost of predicting class $i$.

\textbf{Step 2 (the minimizer is a one-hot vector).} A linear function on the simplex $\Delta^k$ attains its minimum at a vertex. The vertices are the one-hot vectors $\bm{e_1},\dots,\bm{e_k}$, with $R(\bm{e_i})=\bar c_i$. Hence $\min_{\bm p\in\Delta^k}R(\bm p)=\min_i \bar c_i$, attained at $\bm{e_{i^\star}}$ for any $i^\star\in\arg\min_i \bar c_i$. The minimizer is unique exactly when $\arg\min_i \bar c_i$ is a single class; otherwise the minimizers are the convex combinations of the tied one-hot vectors.

\textbf{Step 3 (identifying $i^\star$).} The minimizing class is the familiar one: for $c(i,j)=|i-j|$, $\bar c_i=\mathbb{E}_{Y}|i-Y|$ is minimized at a median of $\bm{\pi}$, and for $c(i,j)=(i-j)^2$, $\bar c_i=\mathbb{E}_{Y}(i-Y)^2$ is minimized at the class nearest the mean $\mathbb{E}_Y[Y]$.

\textbf{Step 4 (the calibrated output is generally not optimal).} Comparing the calibrated output against the optimum,
\[
R(\bm{\pi})=\sum_i \pi_i\,\bar c_i\;\ge\;\min_i \bar c_i=R(\bm{e_{i^\star}}),
\]
with equality iff $\bm{\pi}$ places all its mass on $\arg\min_i \bar c_i$. When that set is a single class, equality forces $\bm{\pi}=\bm{e_{i^\star}}$, i.e.\ $\bm{\pi}$ is itself a one-hot vector. Thus, unless $\bm{\pi}$ is already concentrated on the classes of least expected cost, OT drives the output to the peaked $\bm{e_{i^\star}}$ rather than the calibrated $\bm{\pi}(\bm x)$, exactly the behavior the example anticipated.

\textbf{Step 5 (ties for $c(i,j)=|i-j|$).} Suppose $\bm{\pi}$ is not one-hot and minimizes $R$, and let $a<b$ be the smallest and largest classes with $\pi_i>0$. By Step 4, $a,b\in\arg\min_i\bar c_i$. Since $|a+1-Y|-|a-Y|$ equals $1$ if $Y\le a$ and $-1$ if $Y>a$, and $\pi_j=0$ for $j<a$,
\[
\bar c_{a+1}-\bar c_a=\mathbb{P}(Y\le a)-\mathbb{P}(Y>a)=\pi_a-(1-\pi_a)=2\pi_a-1\ge 0.
\]
Symmetrically, $\bar c_{b-1}-\bar c_b=2\pi_b-1\ge 0$. Hence $\pi_a,\pi_b\ge 1/2$, and since $\pi_a+\pi_b\le 1$, $\pi_a=\pi_b=1/2$ and $\pi_i=0$ for all other $i$.
\end{proof}

\section{Additional Experiments} \label{app:additional_experiments}

\subsection{Comparing \mymethod\ Against CORN Baselines on the CORN Datasets}
In Table \ref{tab:results_new_data} we provide the MAE results of our method trained on AFAD and Fireman datasets additionally to the results from \citet{shi2023deep} for CE-NN, OR-NN, CORAL and CORN, where we borrowed also their results. We train our model with the same backbone, ResNet-34 for AFAD dataset, and with a two-layer MLP with a hidden dimension of 300 for Fireman dataset. Both datasets are balanced and the train, validation and test splits are the same as in \citet{shi2023deep}. We train our method five times with different random initialization seeds. Our method outperforms the baselines on both datasets.

\begin{table}[h]
\caption{Test MAE of Methods Trained on AFAD and Fireman Datasets}
\begin{center}
\resizebox{0.45\linewidth}{!}
{\begin{tabular}{lcc}
\toprule
\textbf{Method} & \textbf{AFAD} & \textbf{Fireman} \\ \midrule
CE-NN           & 3.28 $\pm$ 0.04       & 0.8 $\pm$ 0.01     \\  
OR-NN        & 2.85 $\pm$ 0.03       & 0.76 $\pm$ 0.01      \\ 
CORAL        & 2.99 $\pm$ 0.03       & 0.82 $\pm$ 0.01     \\ 
CORN     & 2.81 $\pm$ 0.02       & 0.76 $\pm$ 0.01           \\
\mymethod\        & \textbf{2.645 $\pm$ 0.02}      & \textbf{0.755 $\pm$ 0.003}   \\ 
\bottomrule
\end{tabular}}
\label{tab:results_new_data}
\end{center}
\end{table}

\subsection{Comparing \mymethod\ Against Simple Constraint-Unimodal Baseline}
We conduct an additional experiment to compare our method with a simple baseline classifier trained using cross-entropy loss and a unimodality constraint. In this baseline, the model predicts a K-dimensional probability vector for each sample, and the unimodality constraint is enforced by minimizing pairwise distances between the predicted probability values. Specifically, the distances are set to be negative for probabilities at indices lower than the target label and positive for indices higher than the target label.

The results, shown in Table \ref{tab:rank_consisten_baseline}, indicate that the baseline achieves near-unimodal distributions (~80\% unimodality) on the Fireman dataset but does not guarantee perfect unimodality. Additionally, the MAE of this baseline is higher compared to \mymethod. Notably, when applied to the AFAD dataset with the same training parameters, the baseline fails to produce unimodal predictions, highlighting its limitations in maintaining unimodality across different datasets.

\begin{table}[h]
\caption{Performance Comparison on Balanced Datasets (AFAD and Fireman)}
\begin{center}
\resizebox{0.8\linewidth}{!}{
\begin{tabular}{lcccc}
\toprule
\textbf{Method} & \multicolumn{2}{c}{\textbf{AFAD (balanced)}} & \multicolumn{2}{c}{\textbf{Fireman (balanced)}} \\
                & \textbf{MAE $\downarrow$} & \textbf{Unimodality $\uparrow$} & \textbf{MAE $\downarrow$} & \textbf{Unimodality $\uparrow$} \\ \midrule
\mymethod\        & \textbf{$2.64 \pm 0.02$}          & \textbf{$1.0 \pm 0.0$}                  & \textbf{$0.755 \pm 0.003$}         & \textbf{$1.0 \pm 0.0$}                  \\ 
Classifier with Unimodality & $2.846 \pm 0.04$   & $0.11 \pm 0.04$           & $0.808 \pm 0.003$         & $0.865 \pm 0.05$           \\ 
\bottomrule
\end{tabular}
}
\label{tab:rank_consisten_baseline}
\end{center}
\end{table}

\subsection{Computational Cost}

In this section, the computational cost associated with both the backbone training and the calibration phase is analyzed. The calibration stage introduces minimal overhead in comparison to the primary training phase. Specifically, it involves the optimization of only the scale head parameters $\bm\theta_{\sigma}$, while the backbone model remains fixed throughout. Since $\bm\theta_{\sigma}$ constitutes a parameter set that is several orders of magnitude smaller than that of the backbone, and no gradient computation or backpropagation is conducted through the backbone, the additional training cost incurred by the calibration phase is negligible.

To empirically validate the efficiency of the calibration phase, Table~\ref{tab:training_time} presents the wall-clock training durations for both phases across three datasets. The results demonstrate that Phase~2 consistently requires substantially less time than Phase~1.

\begin{table}[H]
    \caption{Wall-Clock Training Time Comparison Between Phase~1 (OT-Based Training) and Phase~2 (Accuracy-Preserving Calibration)}
    \begin{center}
    \label{tab:training_time}
    \resizebox{0.4\linewidth}{!}{%
    \begin{tabular}{ccc} 
    \toprule
        \bf Dataset & \bf Phase & \bf Time (HH:mm) \\ 
        \midrule
        \multirow{2}{*}{EVA}
        & Phase 1 & 04:03 \\
        & Phase 2 & \textbf{00:47} \\
        \midrule
        \multirow{2}{*}{AAF} 
        & Phase 1 & 04:44 \\
        & Phase 2 & \textbf{00:37} \\
        \midrule
        \multirow{2}{*}{FGNET}
        & Phase 1 & 02:14 \\
        & Phase 2 & \textbf{00:35} \\
        \bottomrule
    \end{tabular}%
    }
    \end{center}  
\end{table}

\subsection{Hyperparameter Sensitivity}

Overall, no unusual sensitivity was observed during training. Among the hyperparameters, the cost function used in the OT loss plays the most critical role. This cost function encodes prior knowledge about the ordinal relationship between classes and directly influences the magnitude of the gradient updates -- larger cost values for distant class pairs amplify the penalization of large errors.

Empirical evidence suggests that selecting a cost function with linear structure (i.e., $m = 1$) yields superior performance across multiple evaluation metrics. To further investigate the effect of this choice, an additional experiment was conducted on the FG-NET dataset, comparing the performance of two models with different cost function hyperparameters: $m = 1$ and $m = 2$. The results, summarized in Table~\ref{tab:sensitivity}, demonstrate that a quadratic cost ($m = 2$) leads to degraded performance, confirming the importance of selecting an appropriate cost structure for the OT loss.

\begin{table}[H]
    \caption{Sensitivity of the Cost Metric Parameter $m$ on Performance Metrics (FG-NET Dataset)}
    \begin{center}
    \label{tab:sensitivity}
    \resizebox{0.9\linewidth}{!}{%
    \begin{tabular}{ccccccc} 
    \toprule
        \bf Method & \bf MAE $\downarrow$ & \bf OOA $\uparrow$ & \bf Spearman $\uparrow$ & \bf QWK $\uparrow$ & \bf \% Unimodal $\uparrow$ & \bf ECE ($b{=}10$) $\downarrow$ \\ 
        \midrule
        \mymethod\ ($m = 1$) & \textbf{.31 $\pm$ .08} & \textbf{.99 $\pm$ .02} & \textbf{.87 $\pm$ .03} & \textbf{.88 $\pm$ .01} & \textbf{1 $\pm$ 0} & \textbf{.07 $\pm$ .02} \\
        \mymethod\ ($m = 2$) & .35 $\pm$ .07 & .98 $\pm$ .01 & .85 $\pm$ .03 & .85 $\pm$ .02 & 1 $\pm$ 0 & .12 $\pm$ .03 \\
        \bottomrule
    \end{tabular}%
    }
    \end{center}  
\end{table}

\subsection{Statistical Significance}\label{app:significance}
We assess the significance of the results in Table~\ref{tab:real_results}. Following the protocol of \citet{demvsar2006statistical} for comparisons across multiple datasets, we report, on the per-dataset means of the six image benchmarks, the Wilcoxon signed-rank test and a paired $t$-test (Table~\ref{tab:sig_across}), where W/T/L counts datasets in which \mymethod\ is better/tied/worse and, with $n=6$, the smallest attainable Wilcoxon $p$ is $0.0312$. We also report per-dataset $t$-tests (Tables~\ref{tab:sig_mae} and~\ref{tab:sig_ece}). Lower is better for both metrics; $p<0.05$ is shown in bold.

\begin{table}[H]
\centering
\small
\caption{Across datasets: \mymethod\ vs.\ each baseline.}
\label{tab:sig_across}
\resizebox{0.65\linewidth}{!}{
\begin{tabular}{l ccc ccc}
\toprule
 & \multicolumn{3}{c}{\textbf{MAE}} & \multicolumn{3}{c}{\textbf{ECE}} \\
\cmidrule(lr){2-4}\cmidrule(lr){5-7}
Baseline & W/T/L & Wilcoxon & $t$-test & W/T/L & Wilcoxon & $t$-test \\
\midrule
ORCU        & 5/0/1 & .063          & .052          & 4/0/2 & .56           & .32 \\
SORD        & 6/0/0 & \textbf{.031} & \textbf{.024} & 5/0/1 & .063          & .056 \\
Liu         & 6/0/0 & \textbf{.031} & .076          & 6/0/0 & \textbf{.031} & \textbf{.004} \\
Beckham     & 6/0/0 & \textbf{.031} & \textbf{.007} & 6/0/0 & \textbf{.031} & \textbf{.002} \\
CORN        & 6/0/0 & \textbf{.031} & \textbf{.004} & \multicolumn{3}{c}{-- (no ECE)} \\
POM         & 6/0/0 & \textbf{.031} & \textbf{.034} & 6/0/0 & \textbf{.031} & \textbf{.002} \\
UnimodalNet & 6/0/0 & \textbf{.031} & \textbf{.002} & 6/0/0 & \textbf{.031} & \textbf{.002} \\
DLDL        & 6/0/0 & \textbf{.031} & \textbf{.014} & 6/0/0 & \textbf{.031} & \textbf{.002} \\
\bottomrule
\end{tabular}
}
\end{table}

\begin{table}[H]
\centering
\caption{Per-dataset MAE significance ($p$): \mymethod\ vs.\ each baseline.}
\label{tab:sig_mae}
\resizebox{0.77\linewidth}{!}{
\begin{tabular}{l cccccccc}
\toprule
Dataset & ORCU & SORD & Liu & Beckham & CORN & POM & UnimNet & DLDL \\
\midrule
Adience     & .52  & .86           & .85  & .35           & \textbf{.028} & .39           & .13           & .49 \\
RetinaMNIST & .070 & \textbf{\textless.001} & .52  & \textbf{\textless.001} & \textbf{.004} & \textbf{\textless.001} & \textbf{.003} & \textbf{.003} \\
FG-NET      & .18  & .34           & .80  & \textbf{.026} & .25           & .39           & .13           & .13 \\
AAF         & .16  & .12           & .25  & \textbf{.031} & \textbf{.004} & \textbf{.029} & \textbf{.044} & \textbf{\textless.001} \\
SCUT-FBP    & .14  & \textbf{\textless.001} & \textbf{.003} & \textbf{.047} & \textbf{\textless.001} & \textbf{.026} & \textbf{.004} & \textbf{\textless.001} \\
EVA         & \textbf{.004} & \textbf{.037} & \textbf{\textless.001} & \textbf{.042} & \textbf{\textless.001} & \textbf{.009} & \textbf{\textless.001} & \textbf{.001} \\
\bottomrule
\end{tabular}
}
\end{table}

\begin{table}[H]
\centering
\caption{Per-dataset ECE significance ($p$): \mymethod\ vs.\ each baseline (CORN reports no ECE).}
\label{tab:sig_ece}
\resizebox{0.725\linewidth}{!}{
\begin{tabular}{l ccccccc}
\toprule
Dataset & ORCU & SORD & Liu & Beckham & POM & UnimNet & DLDL \\
\midrule
Adience     & .32           & \textbf{.005} & \textbf{\textless.001} & \textbf{\textless.001} & \textbf{\textless.001} & \textbf{\textless.001} & \textbf{\textless.001} \\
RetinaMNIST & \textbf{\textless.001} & \textbf{\textless.001} & \textbf{\textless.001} & \textbf{\textless.001} & \textbf{\textless.001} & \textbf{.002} & \textbf{\textless.001} \\
FG-NET      & .096          & \textbf{\textless.001} & .51           & \textbf{\textless.001} & \textbf{\textless.001} & \textbf{.001} & \textbf{\textless.001} \\
AAF         & .66           & \textbf{\textless.001} & \textbf{\textless.001} & \textbf{.002} & \textbf{\textless.001} & \textbf{\textless.001} & \textbf{\textless.001} \\
SCUT-FBP    & .29           & .10           & \textbf{\textless.001} & \textbf{.021} & \textbf{\textless.001} & \textbf{\textless.001} & \textbf{\textless.001} \\
EVA         & .79           & .31           & \textbf{\textless.001} & .055          & \textbf{\textless.001} & \textbf{\textless.001} & \textbf{\textless.001} \\
\bottomrule
\end{tabular}
}
\end{table}

\subsection{Calibration Beyond 10-Bin ECE}\label{app:calib_metrics}
To evaluate calibration more thoroughly, we use the additional experiments described in Appendix~\ref{app:heldout}, in which the backbone of each trial is trained on 80\% of the training split and the scale head is fitted on held-out data that the backbone never sees.

\begin{figure}[ht]
    \centering
    \includegraphics[width=\linewidth]{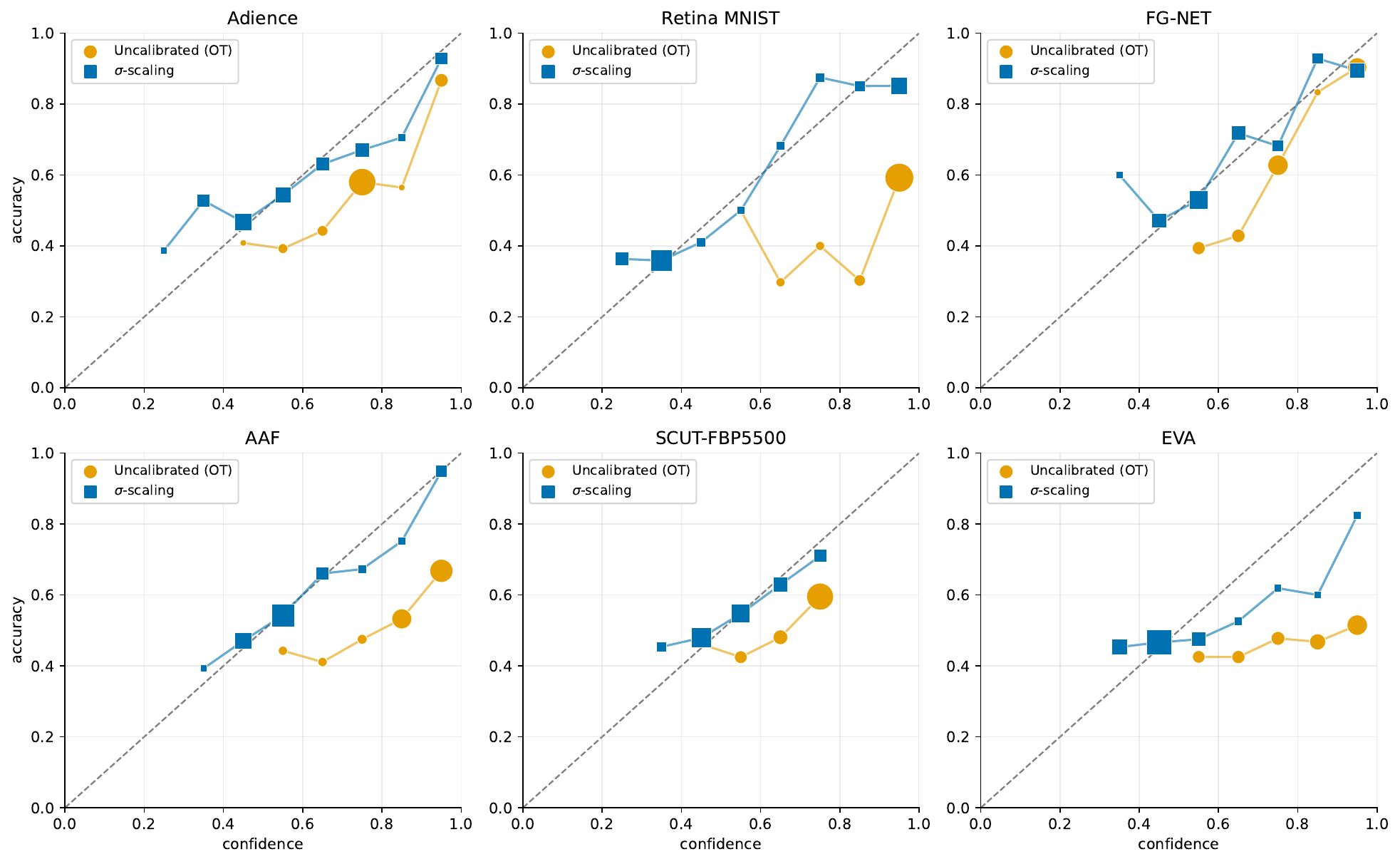}
    \caption{Reliability diagrams before and after $\sigma$-scaling on all six datasets, with test predictions pooled over the five trials. Marker size is proportional to the number of samples in the bin.}
    \label{fig:reliability_all}
\end{figure}

The ECE in the main text uses ten equal-width bins over the confidence of the predicted class. Table~\ref{tab:calib_metrics} also reports the adaptive ECE, which uses equal-mass bins~\citep{nixon2019measuring}, the classwise ECE, which measures the calibration of every class probability and not only of the predicted class~\citep{kull2019beyond}, the debiased ECE~\citep{kumar2019verified}, the negative log-likelihood (NLL), and the Brier score. Calibration improves every metric on every dataset, while MAE is identical before and after calibration, as Lemma~\ref{lemma2} predicts. Figure~\ref{fig:reliability_all} shows the corresponding reliability diagrams.

\begin{table}[ht]
    \caption{Calibration metrics before (\xmark) and after (\cmark) the accuracy-preserving calibration, mean $\pm$ std over five trials. Lower is better for all metrics.}
    \label{tab:calib_metrics}
    \begin{center}
    \resizebox{\linewidth}{!}{%
    \begin{tabular}{llccccccc}
    \toprule
        \bf Dataset & \bf Calibration & \bf MAE $\downarrow$ & \bf ECE $\downarrow$ & \bf Adaptive ECE $\downarrow$ & \bf Classwise ECE $\downarrow$ & \bf Debiased ECE $\downarrow$ & \bf NLL $\downarrow$ & \bf Brier $\downarrow$ \\
        \midrule
\multirow{2}{*}{Adience} & \cmark & .481 $\pm$ .068 & \textbf{.065 $\pm$ .044} & \textbf{.070 $\pm$ .041} & \textbf{.040 $\pm$ .005} & \textbf{.091 $\pm$ .055} & \textbf{1.14 $\pm$ 0.13} & \textbf{.559 $\pm$ .075} \\
 & \xmark & .481 $\pm$ .068 & .191 $\pm$ .041 & .191 $\pm$ .041 & .052 $\pm$ .010 & .198 $\pm$ .038 & 1.60 $\pm$ 0.26 & .603 $\pm$ .083 \\
\midrule
\multirow{2}{*}{Retina MNIST} & \cmark & .673 $\pm$ .009 & \textbf{.073 $\pm$ .016} & \textbf{.104 $\pm$ .022} & \textbf{.062 $\pm$ .003} & \textbf{.074 $\pm$ .022} & \textbf{1.66 $\pm$ 0.26} & \textbf{.594 $\pm$ .005} \\
 & \xmark & .673 $\pm$ .009 & .386 $\pm$ .019 & .383 $\pm$ .015 & .160 $\pm$ .007 & .394 $\pm$ .017 & 5.74 $\pm$ 0.20 & .816 $\pm$ .027 \\
\midrule
\multirow{2}{*}{FG-NET} & \cmark & .370 $\pm$ .047 & \textbf{.101 $\pm$ .026} & \textbf{.158 $\pm$ .023} & \textbf{.050 $\pm$ .009} & \textbf{.060 $\pm$ .058} & \textbf{0.92 $\pm$ 0.10} & \textbf{.463 $\pm$ .040} \\
 & \xmark & .370 $\pm$ .047 & .142 $\pm$ .044 & .161 $\pm$ .025 & .054 $\pm$ .012 & .122 $\pm$ .053 & 1.14 $\pm$ 0.14 & .473 $\pm$ .055 \\
\midrule
\multirow{2}{*}{AAF} & \cmark & .451 $\pm$ .017 & \textbf{.023 $\pm$ .009} & \textbf{.037 $\pm$ .007} & \textbf{.030 $\pm$ .003} & \textbf{.028 $\pm$ .013} & \textbf{1.00 $\pm$ 0.02} & \textbf{.541 $\pm$ .012} \\
 & \xmark & .451 $\pm$ .017 & .286 $\pm$ .013 & .286 $\pm$ .013 & .097 $\pm$ .005 & .298 $\pm$ .015 & 1.68 $\pm$ 0.05 & .671 $\pm$ .023 \\
\midrule
\multirow{2}{*}{SCUT-FBP5500} & \cmark & .495 $\pm$ .023 & \textbf{.037 $\pm$ .012} & \textbf{.051 $\pm$ .010} & \textbf{.029 $\pm$ .004} & \textbf{.031 $\pm$ .012} & \textbf{1.10 $\pm$ 0.04} & \textbf{.587 $\pm$ .011} \\
 & \xmark & .495 $\pm$ .023 & .164 $\pm$ .016 & .164 $\pm$ .015 & .048 $\pm$ .003 & .165 $\pm$ .016 & 1.37 $\pm$ 0.13 & .627 $\pm$ .017 \\
\midrule
\multirow{2}{*}{EVA} & \cmark & .573 $\pm$ .013 & \textbf{.056 $\pm$ .013} & \textbf{.079 $\pm$ .016} & \textbf{.034 $\pm$ .002} & \textbf{.048 $\pm$ .028} & \textbf{1.17 $\pm$ 0.02} & \textbf{.638 $\pm$ .007} \\
 & \xmark & .573 $\pm$ .013 & .331 $\pm$ .012 & .331 $\pm$ .012 & .137 $\pm$ .007 & .347 $\pm$ .015 & 2.47 $\pm$ 0.16 & .805 $\pm$ .026 \\
\bottomrule
    \end{tabular}%
    }
    \end{center}
\end{table}

\subsection{Held-Out Calibration Set and Other Accuracy-Preserving Methods}\label{app:heldout}
In the main text, the scale head is fitted on the training data. Here, in each of five trials per dataset, the backbone is trained on 80\% of the training split and the remaining 20\% is held out for calibration. For Adience, we hold out 20\% of the training people rather than images, so that, as in the Adience test folds, the held-out people are never seen during training. Half of them are used for fitting and the other half replace the Adience validation set for model selection, since that set shares people with the training split. For the other datasets, model selection uses the validation split.

On the held-out set, we fit the scale head, global temperature scaling (TS)~\citep{guo2017calibration} and adaptive temperature scaling (ATS)~\citep{balanya2024adaptive}. For the scale head and ATS, the weight decay, chosen from $\{10^{-4}, 10^{-3}, 10^{-2}, 10^{-1}\}$, and the early-stopping epoch are selected by ECE on the selection data. Table~\ref{tab:heldout} reports all metrics, together with the scale head fitted on the training data as in the main text. The numbers differ from those in the main text, where each backbone is trained on the full training split and TS is fitted on the validation split. Fitting the scale head on held-out data gives calibration comparable to or better than fitting it on the training data on all six datasets, so the calibration reported in the main text is not an artifact of reusing the training data. All three methods improve every metric over the uncalibrated model on every dataset, and none of them is best on every dataset and metric.

\begin{table}[ht]
    \caption{Calibration metrics on the held-out protocol, mean $\pm$ std over five trials. MAE is identical across the rows of each dataset. Lower is better for all metrics.}
    \label{tab:heldout}
    \begin{center}
    \resizebox{\linewidth}{!}{%
    \begin{tabular}{llcccccc}
    \toprule
        \bf Dataset & \bf Method & \bf ECE $\downarrow$ & \bf Adaptive ECE $\downarrow$ & \bf Classwise ECE $\downarrow$ & \bf Debiased ECE $\downarrow$ & \bf NLL $\downarrow$ & \bf Brier $\downarrow$ \\
        \midrule
\multirow{5}{*}{Adience} & Uncalibrated & .191 $\pm$ .041 & .191 $\pm$ .041 & .052 $\pm$ .010 & .198 $\pm$ .038 & 1.60 $\pm$ 0.26 & .603 $\pm$ .083 \\
 & $\sigma$-scaling (train) & .090 $\pm$ .027 & .091 $\pm$ .026 & .043 $\pm$ .006 & .113 $\pm$ .028 & 1.13 $\pm$ 0.12 & .564 $\pm$ .057 \\
 & $\sigma$-scaling (held-out) & .065 $\pm$ .044 & .070 $\pm$ .041 & .040 $\pm$ .005 & .091 $\pm$ .055 & 1.14 $\pm$ 0.13 & .559 $\pm$ .075 \\
 & TS (held-out) & .039 $\pm$ .010 & .083 $\pm$ .006 & .039 $\pm$ .003 & .061 $\pm$ .017 & 1.20 $\pm$ 0.14 & .556 $\pm$ .067 \\
 & ATS (held-out) & .060 $\pm$ .026 & .072 $\pm$ .024 & .039 $\pm$ .005 & .083 $\pm$ .040 & 1.23 $\pm$ 0.16 & .564 $\pm$ .069 \\
\midrule
\multirow{5}{*}{Retina MNIST} & Uncalibrated & .386 $\pm$ .019 & .383 $\pm$ .015 & .160 $\pm$ .007 & .394 $\pm$ .017 & 5.74 $\pm$ 0.20 & .816 $\pm$ .027 \\
 & $\sigma$-scaling (train) & .072 $\pm$ .009 & .097 $\pm$ .020 & .061 $\pm$ .004 & .086 $\pm$ .019 & 1.80 $\pm$ 0.14 & .595 $\pm$ .007 \\
 & $\sigma$-scaling (held-out) & .073 $\pm$ .016 & .104 $\pm$ .022 & .062 $\pm$ .003 & .074 $\pm$ .022 & 1.66 $\pm$ 0.26 & .594 $\pm$ .005 \\
 & TS (held-out) & .231 $\pm$ .012 & .229 $\pm$ .013 & .108 $\pm$ .006 & .245 $\pm$ .016 & 2.49 $\pm$ 0.08 & .664 $\pm$ .014 \\
 & ATS (held-out) & .086 $\pm$ .040 & .143 $\pm$ .042 & .084 $\pm$ .021 & .136 $\pm$ .090 & 1.67 $\pm$ 0.12 & .644 $\pm$ .043 \\
\midrule
\multirow{5}{*}{FG-NET} & Uncalibrated & .142 $\pm$ .044 & .161 $\pm$ .025 & .054 $\pm$ .012 & .122 $\pm$ .053 & 1.14 $\pm$ 0.14 & .473 $\pm$ .055 \\
 & $\sigma$-scaling (train) & .092 $\pm$ .019 & .152 $\pm$ .027 & .049 $\pm$ .010 & .074 $\pm$ .047 & 1.03 $\pm$ 0.17 & .464 $\pm$ .031 \\
 & $\sigma$-scaling (held-out) & .101 $\pm$ .026 & .158 $\pm$ .023 & .050 $\pm$ .009 & .060 $\pm$ .058 & 0.92 $\pm$ 0.10 & .463 $\pm$ .040 \\
 & TS (held-out) & .085 $\pm$ .028 & .142 $\pm$ .020 & .045 $\pm$ .011 & .077 $\pm$ .036 & 0.93 $\pm$ 0.10 & .449 $\pm$ .031 \\
 & ATS (held-out) & .102 $\pm$ .029 & .125 $\pm$ .024 & .047 $\pm$ .006 & .075 $\pm$ .086 & 1.12 $\pm$ 0.23 & .440 $\pm$ .038 \\
\midrule
\multirow{5}{*}{AAF} & Uncalibrated & .286 $\pm$ .013 & .286 $\pm$ .013 & .097 $\pm$ .005 & .298 $\pm$ .015 & 1.68 $\pm$ 0.05 & .671 $\pm$ .023 \\
 & $\sigma$-scaling (train) & .040 $\pm$ .020 & .048 $\pm$ .016 & .033 $\pm$ .003 & .051 $\pm$ .018 & 1.03 $\pm$ 0.02 & .545 $\pm$ .013 \\
 & $\sigma$-scaling (held-out) & .023 $\pm$ .009 & .037 $\pm$ .007 & .030 $\pm$ .003 & .028 $\pm$ .013 & 1.00 $\pm$ 0.02 & .541 $\pm$ .012 \\
 & TS (held-out) & .106 $\pm$ .014 & .107 $\pm$ .014 & .044 $\pm$ .003 & .110 $\pm$ .012 & 1.12 $\pm$ 0.02 & .558 $\pm$ .015 \\
 & ATS (held-out) & .019 $\pm$ .005 & .045 $\pm$ .008 & .030 $\pm$ .004 & .032 $\pm$ .009 & 1.03 $\pm$ 0.02 & .545 $\pm$ .013 \\
\midrule
\multirow{5}{*}{SCUT-FBP5500} & Uncalibrated & .164 $\pm$ .016 & .164 $\pm$ .015 & .048 $\pm$ .003 & .165 $\pm$ .016 & 1.37 $\pm$ 0.13 & .627 $\pm$ .017 \\
 & $\sigma$-scaling (train) & .055 $\pm$ .026 & .067 $\pm$ .019 & .031 $\pm$ .003 & .055 $\pm$ .033 & 1.12 $\pm$ 0.06 & .591 $\pm$ .012 \\
 & $\sigma$-scaling (held-out) & .037 $\pm$ .012 & .051 $\pm$ .010 & .029 $\pm$ .004 & .031 $\pm$ .012 & 1.10 $\pm$ 0.04 & .587 $\pm$ .011 \\
 & TS (held-out) & .025 $\pm$ .018 & .060 $\pm$ .015 & .032 $\pm$ .003 & .039 $\pm$ .025 & 1.15 $\pm$ 0.07 & .592 $\pm$ .012 \\
 & ATS (held-out) & .033 $\pm$ .009 & .054 $\pm$ .012 & .029 $\pm$ .004 & .013 $\pm$ .014 & 1.11 $\pm$ 0.06 & .586 $\pm$ .014 \\
\midrule
\multirow{5}{*}{EVA} & Uncalibrated & .331 $\pm$ .012 & .331 $\pm$ .012 & .137 $\pm$ .007 & .347 $\pm$ .015 & 2.47 $\pm$ 0.16 & .805 $\pm$ .026 \\
 & $\sigma$-scaling (train) & .070 $\pm$ .012 & .085 $\pm$ .010 & .036 $\pm$ .003 & .073 $\pm$ .026 & 1.20 $\pm$ 0.03 & .645 $\pm$ .011 \\
 & $\sigma$-scaling (held-out) & .056 $\pm$ .013 & .079 $\pm$ .016 & .034 $\pm$ .002 & .048 $\pm$ .028 & 1.17 $\pm$ 0.02 & .638 $\pm$ .007 \\
 & TS (held-out) & .165 $\pm$ .015 & .163 $\pm$ .013 & .076 $\pm$ .007 & .168 $\pm$ .016 & 1.41 $\pm$ 0.07 & .673 $\pm$ .019 \\
 & ATS (held-out) & .030 $\pm$ .006 & .051 $\pm$ .012 & .034 $\pm$ .005 & .033 $\pm$ .030 & 1.19 $\pm$ 0.06 & .635 $\pm$ .012 \\
\bottomrule
    \end{tabular}%
    }
    \end{center}
\end{table}

\section{Technical Details}\label{app:details}
Table~\ref{tab:technical} shows the technical details for the experiments on the real-world benchmark datasets reported in this manuscript.

\begin{table}[H]
    \caption{Technical Details of the Experiments}
    \begin{center}
    \label{tab:technical}
    \resizebox{0.95\linewidth}{!}{%
    \begin{tabular}{lccccccc}
    \toprule
        \bf Dataset & \bf Backbone & \bf Epochs & \bf Batch Size & \bf Initial LR & \bf Decay LR After (epochs) & \bf Weight Decay \\ 
        \midrule
        Adience & ResNet-101 &100 & 64 & $10^{-4}$ & 40 & $10^{-5}$ \\
        FG-Net & ResNet-18 & 100 & 32 & $10^{-4}$ & 40 & $10^{-4}$ \\
        RetinaMNIST & ResNet-18 & 100 & 16 & $10^{-4}$ & 80, 90 & $10^{-4}$ \\
        AAF & ResNet-18 & 100 & 64 & $10^{-4}$ & - & $10^{-3}$ \\
        EVA & ResNet-18 & 100 & 64 & $10^{-4}$ & - & $10^{-5}$ \\
        SCUT-FBP5500 & ResNet-18 & 100 & 64 & $10^{-4}$ & - & $10^{-3}$ \\
        \bottomrule
    \end{tabular}%
    }
    \end{center}
\end{table}

\begin{table}[ht]
    \caption{Post-Hoc Calibration Technical Details}
    \begin{center}
    \label{tab:cal_details}
    \resizebox{0.45\linewidth}{!}{%
    \begin{tabular}{lcc}
    \toprule
        \bf Dataset & \bf Epochs & \bf Learned Parameters \\ 
        \midrule
        Adience & 100 & 250 \\
        FG-Net & 100 & 250 \\
        RetinaMNIST & 100 & 1000 \\
        AAF & 100 & 150 \\
        EVA & 100 & 50 \\
        SCUT-FBP5500 & 100 & 100 \\
        \bottomrule
    \end{tabular}%
    }
    \end{center}
\end{table}

The Adam optimizer was used in all experiments, with the default $\beta = (0.9, 0.999)$.
The means and standard deviations reported in Table~\ref{tab:real_results} of the main paper are based on 5 repetitions of each experiment, differing in weight initialization and random train-test splits, except for Adience, for which we repeated the experiment five times, using the same train-test splits as the creators of the dataset\footnote{\url{https://github.com/GilLevi/AgeGenderDeepLearning/tree/master/Folds/train_val_txt_files_per_fold}}.
For the accuracy-preserving calibration phase, we used early stopping and the number of epochs and learned parameters were changed for each dataset, as shown in Table~\ref{tab:cal_details}.

\section{Datasets}\label{app:datasets}

\begin{table}[h]
    \caption{Benchmark Datasets Characteristics}
    \begin{center}
    
    \label{tab:datasets}
    \resizebox{0.9\linewidth}{!}{%
    \begin{tabular}{llcccc}
    \toprule
        \bf Dataset & \bf Task & \bf Train Images & \bf Val Images & \bf Test Images & \bf Classes \\ 
        \midrule
        Adience & age estimation & \multicolumn{3}{c}{pre-defined splits} & 8 \\
        FG-Net & age estimation & 802 & 100 & 100 & 8 \\
        RetinaMNIST & DR classification & 1080 & 120 & 400 & 5 \\
        AAF & age estimation & 9058 & 1599 & 2665 & 6 \\
        EVA & aesthetics estimation & 3684 & 651 & 766 & 5 \\
        SCUT-FBP5500 & facial beauty prediction & 4250 & 350 & 900 & 8 \\
        Fireman & tabular & 30922 & 1628 & 8138 & 16 \\
    \bottomrule
    \end{tabular}%
    }
    \end{center}

\end{table}

Table~\ref{tab:datasets} contains information on the benchmark datasets used for our experiments. 

\noindent \textbf{Adience}: During training, the images are resized to (256,256). Additionally, a random crop of size 224 and random horizontal flip are applied as augmentations. 

\begin{figure}[!h]
  \centering
  \includegraphics[width=0.6\linewidth]{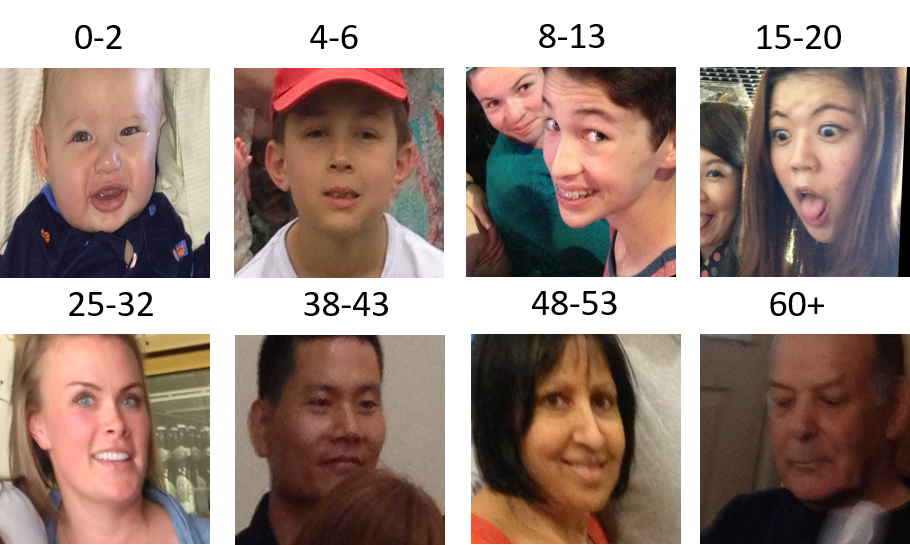}
  \caption{Examples From the Adience Dataset. The age category is indicated above each image.}
  \label{fig:adience}
\end{figure}

\noindent \textbf{FG-Net}: We partitioned the dataset into 8 classes, corresponding to decades. Augmentations are the same as in the Adience experiment.

\begin{figure}[!h]
  \centering
    \includegraphics[width=0.6\linewidth]{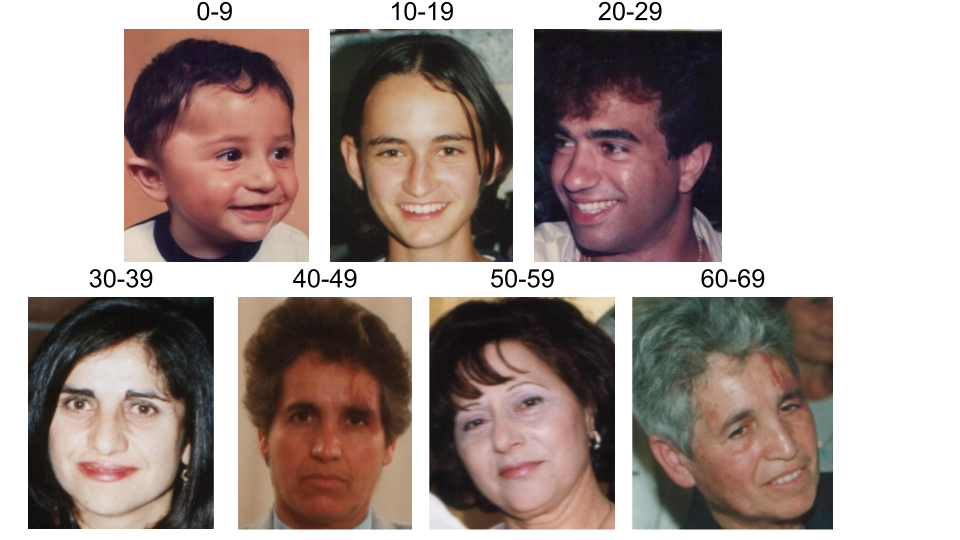}  
    \caption{Examples From the FG-Net Dataset. Age classes are indicated above each image. 
    \label{fig:fgnet}}
\end{figure}

\noindent \textbf{RetinaMNIST} dataset has  5 classes, and we apply random affine, horizontal and vertical flips as augmentations during the training. The size of the images is (28,28) as provided by the dataset contributors. The train/test splits are provided by the contributors and were used as-is.

\begin{figure}[!h]
  \centering
  \includegraphics[width=0.8\linewidth]{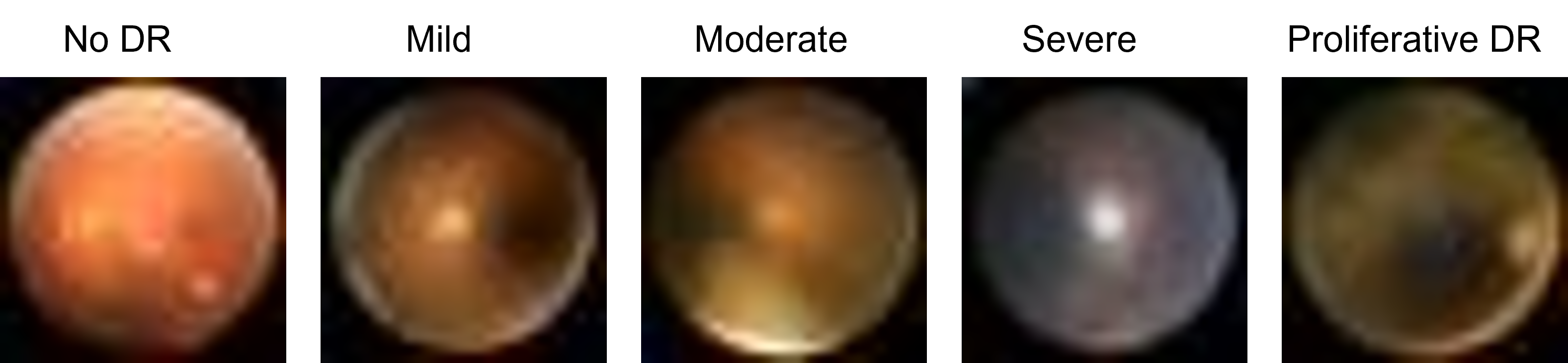}
  \caption{Examples From the Retina MNIST Dataset. Diabetic Retinopathy classes are indicated above.}
  \label{fig:retina}
\end{figure}

\noindent \textbf{SCUT-FBP5500} dataset contains 5500 face images with continuous beauty scores from 1 to 5. We partition the data into 8 classes according to the score. Augmentations are the same as in the Adience experiment. 

\begin{figure}[!h]
  \centering
    \includegraphics[width=0.4\linewidth]{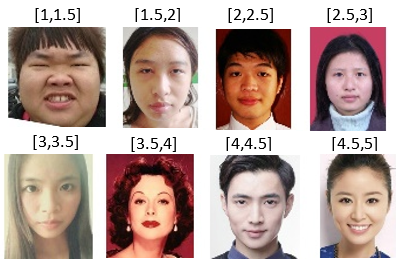}  
    \caption{Examples From the SCUT-FBP5500 Dataset. Beauty classes are indicated above each image. } 
    \label{fig:scut-fbp}
\end{figure}

\noindent \textbf{EVA (Explainable Visual Aesthetics)} dataset contains 5101 images aesthetically ranked from 0 to 10 by multiple voters. We calculate the average score for each image and partition the data into 5 classes in accordance with the average score. Augmentations are the same as in the Adience experiment.

\begin{figure}[!h]
  \centering
    \includegraphics[width=0.65\linewidth]{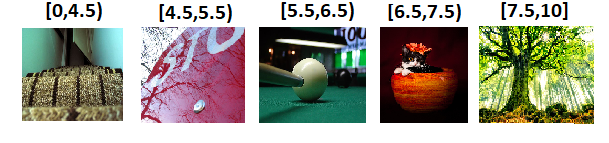}  
    \caption{Examples From the EVA Dataset. Aesthetics classes are indicated above each image. }
    \label{fig:eva}
\end{figure}

\noindent \textbf{AAF (All-Age-Faces)} dataset is already pre-processed and contains 13,322 face images (mostly Asian), distributed across all ages (from 2 to 80). We partitioned the dataset into 6 classes. Augmentations are the same as in the Adience experiment.

\begin{figure}[!h]
  \centering
    \includegraphics[width=0.65\linewidth]{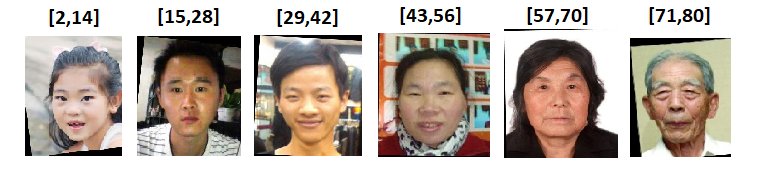}  
    \caption{Examples From the AAF Dataset. Age classes are indicated above each image. } 
    \label{fig:aaf}
\end{figure}

\noindent \textbf{AFAD (The Asian Face data)\footnote{\url{https://github.com/afad-dataset/tarball}}} dataset \citep{niu2016ordinal} contains 165,501 faces in the age range of 15-40 years. No additional preprocessing was applied to this dataset since the faces were already centered. Following \citet{shi2023deep}, we use a balanced version of the AFAD dataset\footnote{\url{https://github.com/Raschka-research-group/corn-ordinal-neuralnet/tree/main/datasets/afad}} with 13 age labels in the age range of 18-30 years, resulting in about 60K samples in total. 

\noindent \textbf{Fireman
\footnote{\url{https://github.com/gagolews/ordinal\_regression\_data}}} tabular dataset contains 40,768 instances, 10 numeric features, and an ordinal response variable with 16 categories. Just like \citet{shi2023deep}, we use a balanced version of this dataset\footnote{\url{https://github.com/Raschka-research-group/corn-ordinal-neuralnet/tree/main/datasets/firemen}} consisting of 2,543 instances per class and 40,688 instances across the 16 ordinal classes. The train, validation, and test splits are the same as in \citet{shi2023deep}.

Figures~\ref{fig:fgnet},~\ref{fig:eva},~\ref{fig:aaf},~\ref{fig:scut-fbp} show examples from the FG-Net, EVA, AAF and SCUT-FBP5500 datasets, respectively. 

\section{Computation Details} 
\label{app:compute}
We implement our model in PyTorch and run experiments on a Linux server with NVIDIA GeForce GTX 1080 Ti, A100 80GB PCIe GPUs and Intel(R) Core(TM) i7-8700 CPU @ 3.20GHz. 

\end{document}